\documentclass[a4paper,fleqn]{cas-sc}

\usepackage[numbers,sort&compress]{natbib}
\setcitestyle{numbers,square}

\usepackage{pifont}
\usepackage{enumitem}
\usepackage{algorithm}
\usepackage{algpseudocode}
\usepackage{subcaption}
\usepackage{placeins}
\usepackage{float}
\usepackage{booktabs}
\usepackage{threeparttable}
\usepackage{tabularx}
\usepackage{ragged2e}
\usepackage[normalem]{ulem}
\usepackage{tikz}

\usepackage{pdfpages}

\usepackage{listings}
\lstdefinestyle{mystyle}{
    commentstyle=\color{codegreen},
    keywordstyle=\color{magenta},
    numberstyle=\tiny\color{codegray},
    stringstyle=\color{codepurple},
    basicstyle=\ttfamily\footnotesize,
    breakatwhitespace=false,         
    breaklines=true,                 
    captionpos=b,                    
    keepspaces=true,                 
    numbers=left,                    
    numbersep=5pt,                  
    showspaces=false,                
    showstringspaces=false,
    showtabs=false,                  
    tabsize=2
}

\definecolor{codegreen}{rgb}{0,0.6,0}
\definecolor{codegray}{rgb}{0.5,0.5,0.5}
\definecolor{codepurple}{rgb}{0.58,0,0.82}
\definecolor{backcolour4Input}{rgb}{0.85,0.95,1}
\definecolor{backcolour4Output}{rgb}{1,0.85,0.95}

\definecolor{HunyadiYellow}{HTML}{C89B3C}
\definecolor{OrangePrompt}{HTML}{FF8000}
\definecolor{SilverPrompt}{HTML}{A9A9A9}
\definecolor{CrimsonPrompt}{HTML}{DC143C}
\definecolor{LavenderPrompt}{HTML}{B57EDC}
\definecolor{CoffeePrompt}{HTML}{6F4E37}

\colorlet{backcolourPart1}{HunyadiYellow!10}
\colorlet{backcolourBase}{OrangePrompt!10}
\colorlet{backcolourPopulation}{SilverPrompt!10}
\colorlet{backcolourHR}{CrimsonPrompt!10}
\colorlet{backcolourAge}{LavenderPrompt!10}
\colorlet{backcolourCoherence}{CoffeePrompt!10}

\def\tsc#1{\csdef{#1}{\textsc{\lowercase{#1}}\xspace}}
\tsc{WGM}
\tsc{QE}
\tsc{EP}
\tsc{PMS}
\tsc{BEC}
\tsc{DE}

\begin{document}
\let\WriteBookmarks\relax
\def\floatpagepagefraction{1}
\def\textpagefraction{.001}
\shorttitle{Evaluating LLM-Generated Synthetic Data}
\shortauthors{N.I-H. Kuo et~al.}

\title [mode = title]{Evaluating the epidemiological fidelity of LLM-generated synthetic cardiovascular cohorts:\\A multi-country benchmarking study}

\author[1]{Nicholas I-Hsien Kuo}[
                        orcid=0000-0001-8749-7280]
\cormark[1]
\fnmark[1]
\ead{n.kuo@unsw.edu.au}
\credit{Conceptualisation, Methodology, Software, Validation, Formal analysis, Investigation, Data curation, Writing -– original draft, Writing -– review \& editing, Visualisation}

\author[1]{Blanca Gallego}
\credit{Conceptualisation, Validation, Writing -– review \& editing, Supervision}

\author[1]{Louisa Jorm}
\credit{Conceptualisation, Validation, Writing -– review \& editing, Supervision, Project administration}

\affiliation[1]{organization={Centre for Big Data Research in Health (CBDRH), The University of New South Wales},
                city={Sydney},
                postcode={2033}, 
                state={New South Wales},
                country={Australia}}

\cortext[cor1]{Corresponding author}
\cortext[cor2]{Principal corresponding author}


\begin{abstract}
Objectives:\\
Large language models (LLMs) are increasingly used to generate synthetic healthcare data, but their fitness for epidemiological research remains uncertain. We evaluated whether LLM-generated cardiovascular cohorts reproduce benchmark population characteristics and risk relationships, and whether epidemiologically informed prompts improve fidelity.\\

\noindent Methods:\\
Twenty-four open-weight and proprietary LLMs generated cohorts of adults aged 30–74 years without prior cardiovascular disease using a common zero-shot prompt. Generated cohorts were compared with four population-based studies from Australia, New Zealand, the United Kingdom, and the United States. Four models were then assessed under six prompting conditions, including prompts specifying epidemiological targets. Evaluation examined similarity to benchmark cohorts, age-stratified distributions, intervariable correlations, and hazard ratios estimated using Cox proportional hazards models.\\

\noindent Results:\\
Under the common prompt, all models generated cohorts that differed substantially from the benchmarks in disease prevalence, smoking, socioeconomic status, and five-year cardiovascular event rates. Greater model size, reasoning capability, and proprietary deployment did not consistently improve population realism. Prompts specifying epidemiological targets improved agreement with target population characteristics for Google AI Mode, but produced inconsistent improvements in the evaluated open-weight models. Closer agreement with population targets coincided with weaker intervariable correlations and did not ensure accurate or precise hazard-ratio estimates.\\

\noindent Conclusions:\\
Plausible risk patterns in LLM-generated cohorts do not establish population representativeness or valid results in downstream analyses. The suitability of LLM-generated cohorts therefore depends on the intended use and requires evaluation of both cohort characteristics and the specific analyses they are expected to support.

\end{abstract}

\begin{keywords}
Large language models \sep Synthetic data \sep Cardiovascular disease \sep Epidemiology \sep Risk prediction
\end{keywords}

\maketitle

\section{Introduction}

Large language models (LLMs) are increasingly used in healthcare~\cite{busch2025current}, education~\cite{wang2026large}, software development~\cite{hou2024large}, and scientific research~\cite{zhang2024comprehensive}. Despite strong general-purpose capabilities~\cite{achiam2023gpt, anthropic2024claude3, team2023gemini, dubey2024llama3, mistralai2025mistral3}, many applications depend on specialised domain knowledge~\cite{chen2025benchmarking, fei2024lawbench}. Their growing use to generate domain-specific synthetic data~\cite{nunes2024health} raises a key question: whether the resulting datasets preserve the characteristics and relationships required for scientific analysis.

High-quality health data are costly to collect, curate, and annotate~\cite{kandpal2025expensive, feifei2010crowdsourcing, cong2022data}; and access is further constrained by privacy, ethical, and regulatory requirements~\cite{malin2026privacy, hhs_hipaa_privacy_rule, eu2016gdpr, oaic_health_privacy}. Synthetic data offer one way to address these constraints. For example, synthetic cardiovascular datasets have been developed for education and methodological use, pairing an analysis-ready cohort with an EMR-style dataset generated from a specified causal structure and published evidence~\cite{Kuo2026PrimeCVD}. LLMs can also generate structured datasets directly from natural-language instructions, potentially reducing dependence on access to patient-level records~\cite{hao2025llmsyn}.

\begin{figure}
    \centering
    \includegraphics[width=\linewidth]{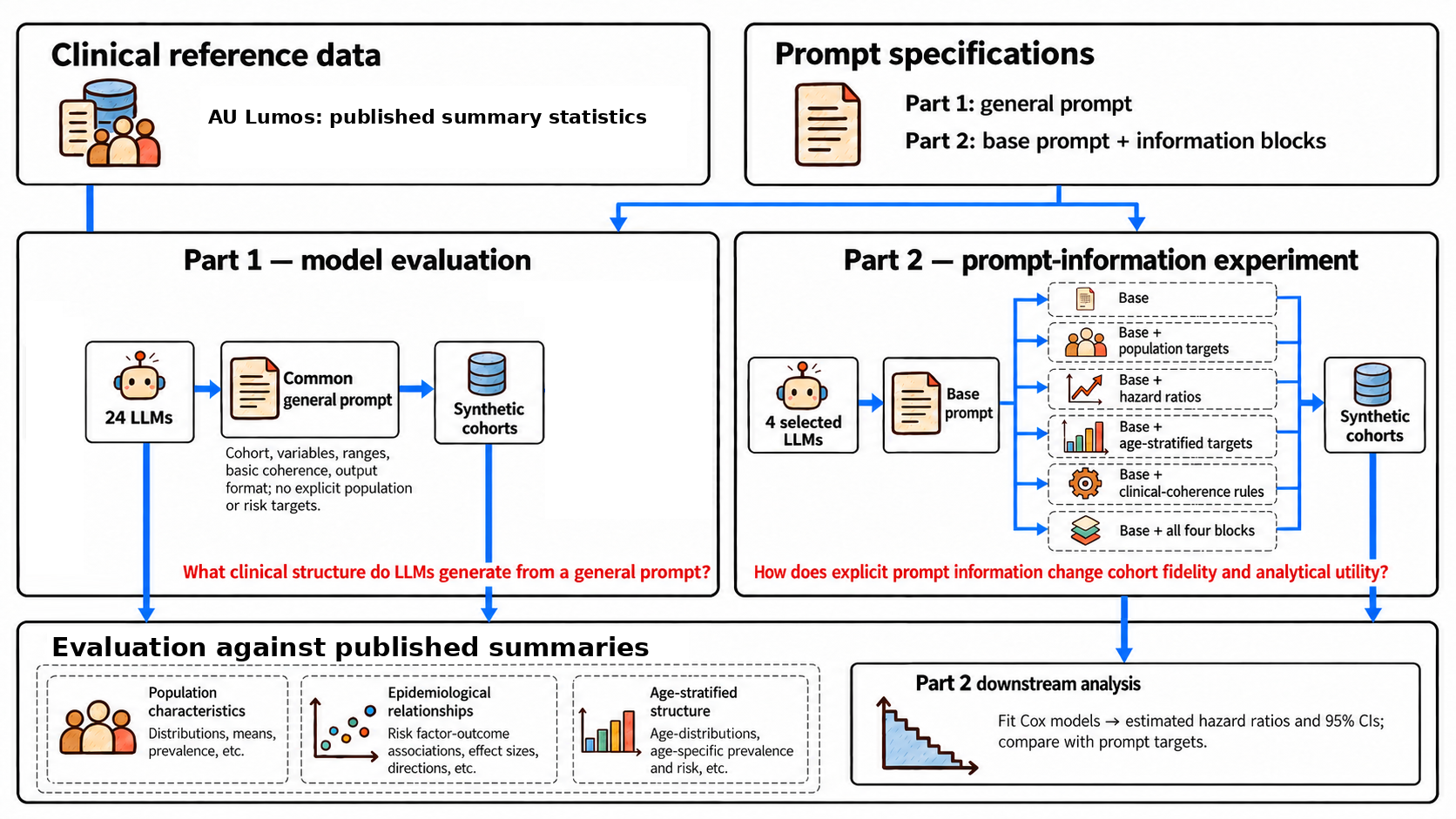}
    \caption{Overview of the two-part evaluation.\newline In Part 1, 24 large language models generated synthetic cardiovascular cohorts using a common zero-shot prompt. Cohorts are compared with aggregate summary statistics from four published population-based studies, examining population characteristics, risk factor associations, and age-stratified distributions. In Part 2, four selected LLMs generate cohorts under six prompting conditions, from a base prompt to a full prompt incorporating population targets, hazard ratios, age-stratified targets, and clinical-coherence rules. The resulting cohorts were assessed using the same fidelity measures, and Cox proportional hazards models were fitted to evaluate preservation of cardiovascular-risk associations.\label{fig:Grand}}
\end{figure}

However, the quality of synthetic data is not captured by distributional similarity alone. Current evaluations often emphasise benchmark performance, predictive accuracy, or similarity to observed data~\cite{vallevik2024can}. These measures can show whether selected data properties are reproduced, but may miss whether the conditional distributions, intervariable relationships, and model-based associations are preserved~\cite{kuo2026synthetic}. A dataset can match marginal distributions while distorting associations, limiting its value for scientific and clinical analysis~\cite{nicholas2025attention, kuo2024ck4gen}. 

Cardiovascular disease (CVD) risk modelling offers a useful test case. Population-based studies from Australia~\cite{kuo2026estimating}, New Zealand~\cite{pylypchuk2018cardiovascular}, the United Kingdom~\cite{hippisley2017development}, and the United States~\cite{khan2024development} report cohort characteristics and multivariable risk-factor associations. These elements are also central to TRIPOD and STROBE reporting recommendations~\cite{collins2015transparent, von2007strengthening}. The published cohort profiles and risk modelling results therefore provide external epidemiological benchmarks for assessing whether synthetic cohorts resemble real populations and preserve meaningful risk relationships.

A prompt can define cohort eligibility, variables, permissible values, output format, and basic clinical logic without specifying the population distribution or epidemiological structure. Whether LLMs can reproduce realistic prevalence patterns, age-related variation, and risk-factor associations from general instructions alone is unclear. Records may be syntactically valid and individually plausible while forming an unrepresentative cohort.

We investigate this question through a two-part experimental design (Fig.~\ref{fig:Grand}): 

\begin{itemize}[leftmargin=10mm, topsep = 0pt, itemsep=0pt]

    \item First, we evaluate 24 open-weight and proprietary LLMs spanning different model families, parameter scales and reasoning capabilities, including healthcare-specialised models. Each generates a cohort of adults aged 30–74 years without prior CVD using a common zero-shot prompt that specifies variables, permissible ranges, clinical-coherence rules, and output format; but no population distributions or cardiovascular-risk targets. This assesses the epidemiological patterns reproduced without explicit guidance.

    \item Second, we evaluate four selected models under six prompting conditions. Population targets, hazard ratios, age-stratified targets, and additional clinical-coherence rules are added to the base prompt separately and in combination. This assesses whether explicit epidemiological information improves cohort fidelity and whether models differ in their responsiveness to that information.
\end{itemize}

We assess overall cohort characteristics, age-stratified prevalence, correlations among variables, and hazard ratios estimated by fitting Cox proportional hazards models~\cite{cox1972regression} to the synthetic data. We compare these properties with published or prompt-specified targets, as applicable, and examine whether gains in one dimension of fidelity coincide with losses in another. The study therefore evaluates how prompt specificity and model characteristics shape the population and epidemiological structure of synthetic CVD cohorts.

\section{Related work}\label{Sec:Related}

Conventional machine-learning approaches to synthetic healthcare data are generally fitted to real patient records. Generative adversarial networks~\cite{goodfellow2014generative, kuo2022health}, variational autoencoders~\cite{kingma2013auto, nicholas2023generating}, and diffusion models~\cite{ho2020denoising, nicholas2023synthetic} learn parameters from a source cohort, then generate new records by sampling from the learned distribution. Their ability to reproduce subgroups, outcomes, and associations depends upon their representation in the training data; and rare characteristics may be particularly difficult to preserve~\cite{marchesi2025generative}. Healthcare applications demonstrate that this data-dependent workflow can generate synthetic patient trajectories from longitudinal structured electronic health records~\cite{figueira2022survey, akagi2026high}.

Using patient records for model training requires secure data access and governance. El Emam et al.’s systematic review~\cite{el2011systematic} identified diverse failure points in health-data disclosure, including retention of direct or overly precise identifiers and linkage of demographic or clinical attributes with external information. By contrast, prompt-based generation can avoid supplying a study’s patient records to the model. This reduces direct dependence on access to sensitive cohorts but does not itself establish that generated data are privacy-preserving. It also raises a different question: whether an LLM given instructions rather than source records can reproduce the population characteristics and epidemiological relationships required for scientific analysis.

Most healthcare applications of LLM-generated synthetic data have focused on producing examples for training or evaluating language models rather than reproducing structured patient populations. Under a teacher--student paradigm, a larger model generates examples to supervise a smaller model~\cite{hinton2015distilling}. Applications include clinical information extraction using synthetic question--answer pairs~\cite{woo2025synthetic}, biomedical instruction tuning~\cite{tran2024bioinstruct}, clinical instruction datasets for language-model adaptation~\cite{corbeil2025modular}, medical reasoning traces~\cite{yu2025finemedlm}, and synthetic clinical notes for International Classification of Diseases coding~\cite{kumichev2024medsyn}. These studies report improved downstream biomedical natural language processing performance while reducing reliance on manually curated examples.

Their evaluations reflect these task-oriented aims. They assess predictive performance using accuracy, F1-score, or balanced accuracy~\cite{brodersen2010balanced}; text similarity using ROUGE~\cite{lin2004rouge}, BERTScore~\cite{zhang2020bertscore}, or BLEURT~\cite{sellam2020bleurt}; AI-judge ratings~\cite{zheng2023judging}; retrieval performance (hit@k)~\cite{bordes2013translating}; and properties such as instruction quality~\cite{yu2025finemedlm}, textual realism~\cite{kumichev2024medsyn}, semantic similarity~\cite{tran2024bioinstruct}, and prompt adherence~\cite{corbeil2025modular}. These measures provide evidence about task performance and properties of generated text, but offer limited evidence about whether synthetic patient data preserve population distributions or clinically meaningful relationships among variables. Assessing that fidelity requires examining both how multiple features relate within patient records and whether the generated cohort reproduces relevant population-level patterns.

We address this gap by comparing LLM-generated cardiovascular cohorts with published aggregate characteristics and risk-factor associations from population-based studies. We assess marginal and age-stratified distributions, intervariable correlations, and Cox-model hazard ratios, and test whether supplying explicit epidemiological targets improves these properties. This approach distinguishes the plausibility of individual records from the population and association fidelity required for epidemiological use.

\newpage

\definecolor{NotReported}{HTML}{E9EEF3}
\definecolor{NotComparable}{HTML}{F5E8CE}

\newpage
\begin{table}[h!]
\centering
\small
\setlength{\tabcolsep}{6pt}
\renewcommand{\arraystretch}{1.15}
\begin{threeparttable}

\caption{Harmonised and reweighted characteristics reported in the published summaries of four population-based cardiovascular risk studies.}

\label{tab:benchmark_cohorts}

\begin{tabular}{p{4cm}llll}
\toprule

\textbf{Published Characteristic} &
\textbf{AU Lumos~\cite{kuo2026estimating}} &
\textbf{NZ PREDICT~\cite{pylypchuk2018cardiovascular}} &
\textbf{UK QRISK3~\cite{hippisley2017development}} &
\textbf{US PREVENT~\cite{khan2024development}} \\

\midrule

\multicolumn{5}{l}{\cellcolor{black!5}\textit{Outcome}} \\

\cellcolor{black!5}CVD event rate &
\cellcolor{black!5}3.95\% &
\cellcolor{black!5}3.83\% &
\cellcolor{black!5}4.61\% &
\cellcolor{black!5}3.25\% \\

\addlinespace

\multicolumn{5}{l}{\textit{Demographics}} \\

Mean age (years) &
50.04 & 53.64 & 42.96 & 52.56 \\

\addlinespace

\multicolumn{5}{l}{\cellcolor{black!5}\textit{Lifestyle factors}} \\

\cellcolor{black!5}Current smoker (\%) &
\cellcolor{black!5}12.49\% &
\cellcolor{black!5}14.63\% &
\cellcolor{black!5}21.86\% &
\cellcolor{black!5}5.98\% \\

\cellcolor{black!5}Ex-smoker (\%) &
\cellcolor{black!5}19.28\% &
\cellcolor{black!5}16.10\% &
\cellcolor{black!5}15.00\% &
\cellcolor{NotReported}--- \\

\cellcolor{black!5}Non-smoker (\%) &
\cellcolor{black!5}68.24\% &
\cellcolor{black!5}69.27\% &
\cellcolor{black!5}44.56\% &
\cellcolor{NotReported}--- \\

\addlinespace

\multicolumn{5}{l}{\textit{Socioeconomic status}} \\

Most disadvantaged & & & & \\

SES quintile 1 (\%) &
20.86\% & 21.74\% &
\cellcolor{NotComparable}\textit{n.c.} &
\cellcolor{NotComparable}\textit{n.c.} \\

SES quintile 2 (\%) &
16.12\% & 18.46\% &
\cellcolor{NotComparable}\textit{n.c.} &
\cellcolor{NotComparable}\textit{n.c.} \\

SES quintile 3 (\%) &
24.02\% & 18.04\% &
\cellcolor{NotComparable}\textit{n.c.} &
\cellcolor{NotComparable}\textit{n.c.} \\

SES quintile 4 (\%) &
17.09\% & 19.62\% &
\cellcolor{NotComparable}\textit{n.c.} &
\cellcolor{NotComparable}\textit{n.c.} \\

SES quintile 5 (\%) &
21.91\% & 22.13\% &
\cellcolor{NotComparable}\textit{n.c.} &
\cellcolor{NotComparable}\textit{n.c.} \\

Least disadvantaged & & & & \\

\addlinespace

\multicolumn{5}{l}{\cellcolor{black!5}\textit{Comorbidities}} \\

\cellcolor{black!5}Diabetes (\%) &
\cellcolor{black!5}6.62\% &
\cellcolor{black!5}14.52\% &
\cellcolor{black!5}1.62\% &
\cellcolor{black!5}10.88\% \\

\cellcolor{black!5}CKD (\%) &
\cellcolor{black!5}0.50\% &
\cellcolor{NotReported}--- &
\cellcolor{NotComparable}\textit{n.c.} &
\cellcolor{NotReported}--- \\

\cellcolor{black!5}AF (\%) &
\cellcolor{black!5}0.83\% &
\cellcolor{black!5}1.36\% &
\cellcolor{black!5}0.45\% &
\cellcolor{NotReported}--- \\

\addlinespace

\multicolumn{5}{l}{\textit{Mean clinical measurements}} \\

BMI (kg/m$^2$) &
28.39 &
\cellcolor{NotReported}--- &
25.63 &
29.00 \\

HbA1c (\%) &
4.75 &
\cellcolor{NotReported}--- &
\cellcolor{NotReported}--- &
5.93 \\

eGFR (mL/min/1.73 m$^2$) &
82.72 &
\cellcolor{NotReported}--- &
\cellcolor{NotReported}--- &
91.00 \\

SBP (mmHg) &
124.96 & 129.00 & 125.86 & 124.76 \\

\bottomrule
\end{tabular}

\begin{tablenotes}[flushleft]
\footnotesize

\item \textbf{Reporting conventions:}\\
\hspace*{5mm}\colorbox{NotReported}{---} \hspace*{5mm}indicates that the corresponding
statistic was not reported in the published summary used
for comparison.\\
\hspace*{5mm}\colorbox{NotComparable}{\textit{n.c.}}
\hspace*{3.5mm}(\textit{non comparabilis}) indicates that the
characteristic was reported but could not be directly
harmonised because\\
\hspace*{16.5mm}of differences in measurement scales,
variable definitions, or reporting categories.

\item \textbf{AU Lumos:}
\hspace*{10mm}Closely matches the harmonised variable set and is
used largely without modification.

\item \textbf{NZ PREDICT:}
\hspace*{5.25mm}CKD, BMI, HbA1c, and eGFR were not reported in
the corresponding baseline table. Socioeconomic\\
\hspace*{26.75mm}quintiles were reversed to match the AU Lumos convention.

\item \textbf{US PREVENT:}
\hspace*{4.5mm}Reports socioeconomic deprivation using the Social
Deprivation Index (SDI), rather than directly\\
\hspace*{26.75mm}comparable SES quintiles. HbA1c was reconstructed from
diabetes-specific summaries; CKD and AF \\
\hspace*{26.75mm}were not
directly comparable.

\item \textbf{UK QRISK3:}
\hspace*{7.5mm}Uses the Townsend deprivation score rather than
SES quintiles. Smoking was reported in five categories\\
\hspace*{26.75mm}and harmonised into three categories. CKD was not
directly comparable.

\item \textbf{Statistical harmonisation:}\\
Reported sex-specific statistics were combined and,
where necessary, reweighted to obtain overall cohort
estimates. Full derivation and weighting procedures
are described in Appendix~\textcolor{red}{B}.

\end{tablenotes}

\end{threeparttable}
\end{table}

\textcolor{white}{.}

\newpage
\begin{table}[p]
\centering
\footnotesize
\caption{Characteristics of the 24 large language models evaluated for synthetic electronic medical record generation.}
\label{tab:llm_models}
\begin{tabularx}{\textwidth}{
p{0.25\textwidth}
p{0.09\textwidth}
p{0.08\textwidth}
p{0.20\textwidth}
p{0.12\textwidth}
X}
\toprule
\textbf{Model evaluated} &
\textbf{Parameters} &
\textbf{Reasoning} &
\textbf{Training paradigm} &
\textbf{Accessibility} &
\textbf{Ref.} \\
\midrule

\cellcolor{black!5}Qwen2.5-1.5B-Instruct &
\cellcolor{black!5}1.5B &
\cellcolor{black!5}No &
\cellcolor{black!5}Instruction tuning (SFT) &
\cellcolor{black!5}Open-weight &
\cellcolor{black!5}\cite{hui2024qwen2, qwen25_15b_instruct}
 \\

\cellcolor{black!5}Qwen2.5-7B-Instruct &
\cellcolor{black!5}7B &
\cellcolor{black!5}No &
\cellcolor{black!5}Instruction tuning (SFT) &
\cellcolor{black!5}Open-weight &
\cellcolor{black!5}\cite{hui2024qwen2, qwen25_7b_instruct}
\\

\cellcolor{black!5}Qwen2.5-32B-Instruct &
\cellcolor{black!5}32B &
\cellcolor{black!5}No &
\cellcolor{black!5}Instruction tuning (SFT) &
\cellcolor{black!5}Open-weight &
\cellcolor{black!5}\cite{hui2024qwen2, qwen25_32b_instruct}
 \\

\cellcolor{black!5}Qwen2.5-Coder-32B-Instruct &
\cellcolor{black!5}32B &
\cellcolor{black!5}No &
\cellcolor{black!5}Instruction tuning (SFT) &
\cellcolor{black!5}Open-weight &
\cellcolor{black!5}\cite{hui2024qwen2, qwen25_coder_32b_instruct}
 \\

\cellcolor{black!5}Qwen2.5-72B-Instruct &
\cellcolor{black!5}72B &
\cellcolor{black!5}No &
\cellcolor{black!5}Instruction tuning (SFT) &
\cellcolor{black!5}Open-weight &
\cellcolor{black!5}\cite{hui2024qwen2, qwen25_72b_instruct}
 \\

\cellcolor{black!5}Qwen3-32B &
\cellcolor{black!5}32B &
\cellcolor{black!5}Partial &
\cellcolor{black!5}Instruction tuning +\newline \cellcolor{black!5}alignment &
\cellcolor{black!5}Open-weight &
\cellcolor{black!5}\cite{yang2025qwen3, qwen3_32b}
 \\\\

DeepSeek-R1-Distill-Qwen-1.5B &
1.5B &
Yes &
Knowledge distillation &
Open-weight &
\cite{guo2025deepseek, deepseek_r1_distill_qwen_15b}
 \\

DeepSeek-R1-Distill-Qwen-7B &
7B &
Yes &
Knowledge distillation &
Open-weight &
\cite{guo2025deepseek, deepseek_r1_distill_qwen_7b}
\\

DeepSeek-R1-Distill-Qwen-32B &
32B &
Yes &
Knowledge distillation &
Open-weight &
\cite{guo2025deepseek, deepseek_r1_distill_qwen_32b}
\\\\

\cellcolor{black!5}Llama-3.1-8B-Instruct &
\cellcolor{black!5}8B &
\cellcolor{black!5}No &
\cellcolor{black!5}Instruction tuning (SFT) &
\cellcolor{black!5}Open-weight &
\cellcolor{black!5}\cite{grattafiori2024llama, llama31_8b_instruct}
\\

\cellcolor{black!5}Llama-3.3-70B-Instruct &
\cellcolor{black!5}70B &
\cellcolor{black!5}No &
\cellcolor{black!5}Instruction tuning (SFT) &
\cellcolor{black!5}Open-weight &
\cellcolor{black!5}\cite{meta2024llama33_modelcard, llama33_70b_instruct}
\\\\

\textcolor{black}{Llama3-Med42-8B} &
\textcolor{black}{8B} &
\textcolor{black}{No} &
\textcolor{black}{Medical instruction tuning (SFT)} &
\textcolor{black}{Open-weight} &
\textcolor{black}{\cite{med42v2, llama3_med42_8b}}
\\\\

\cellcolor{black!5}DeepSeek-R1-Distill-Llama-8B &
\cellcolor{black!5}8B &
\cellcolor{black!5}Yes &
\cellcolor{black!5}Knowledge distillation &
\cellcolor{black!5}Open-weight &
\cellcolor{black!5}\cite{guo2025deepseek, deepseek_r1_distill_llama_8b}
\\

\cellcolor{black!5}DeepSeek-R1-Distill-Llama-\cellcolor{black!5}70B &
\cellcolor{black!5}70B &
\cellcolor{black!5}Yes &
\cellcolor{black!5}Knowledge distillation &
\cellcolor{black!5}Open-weight &
\cellcolor{black!5}\cite{guo2025deepseek, deepseek_r1_distill_llama_70b}
\\\\

Granite-3.1-2B-Instruct &
2B &
No &
Instruction tuning (SFT) &
Open-weight &
\cite{ibm2024docling_rag_granite31, granite31_2b_instruct}
\\\\

\cellcolor{black!5}Mistral-7B-Instruct-v0.3 &
\cellcolor{black!5}7B &
\cellcolor{black!5}No &
\cellcolor{black!5}Instruction tuning (SFT) &
\cellcolor{black!5}Open-weight &
\cellcolor{black!5}\cite{jiang2023mistral7b, mistral7b_instruct_v03}
\\

\cellcolor{black!5}Mistral-Nemo-12B-Instruct &
\cellcolor{black!5}12B &
\cellcolor{black!5}No &
\cellcolor{black!5}Instruction tuning (SFT) &
\cellcolor{black!5}Open-weight &
\cellcolor{black!5}\cite{mistralai2024mistralnemo, mistral_nemo_instruct_2407}
\\

\cellcolor{black!5}Mistral-Small-24B-Instruct &
\cellcolor{black!5}24B &
\cellcolor{black!5}No &
\cellcolor{black!5}Instruction tuning (SFT) &
\cellcolor{black!5}Open-weight &
\cellcolor{black!5}\cite{mistralai2025mistralsmall3, mistral_small_24b_instruct_2501}
\\

\cellcolor{black!5}Mistral-Small-3.1-24B-Instruct &
\cellcolor{black!5}24B &
\cellcolor{black!5}Partial &
\cellcolor{black!5}Instruction tuning +\newline alignment &
\cellcolor{black!5}Open-weight &
\cellcolor{black!5}\cite{mistralai2025mistralsmall31, mistral_small31_24b_instruct_2503}
\\\\

Phi-3.5-Mini-Instruct &
3.8B &
No &
Instruction tuning (SFT) &
Open-weight &
\cite{abdin2024phi3, phi35_mini_instruct}
\\\\

SmolLM2-1.7B-Instruct &
1.7B &
No &
Instruction tuning (SFT) &
Open-weight &
\cite{allal2025smollm2, smollm2_17b_instruct}
\\\\

\cellcolor{black!5}Google AI Mode$^{a}$ &
\cellcolor{black!5}Proprietary &
\cellcolor{black!5}Unknown &
\cellcolor{black!5}Proprietary &
\cellcolor{black!5}Closed-source\newline (web-based) &
\cellcolor{black!5}\cite{google2025gemini35flash}
\\

\cellcolor{black!5}Microsoft Copilot$^{a}$ &
\cellcolor{black!5}Proprietary &
\cellcolor{black!5}Unknown &
\cellcolor{black!5}Proprietary &
\cellcolor{black!5}Closed-source\newline (web-based) &
\cellcolor{black!5}\cite{microsoft2025copilot_thinkdeeper}
\\

\cellcolor{black!5}OpenAI ChatGPT$^{a}$ &
\cellcolor{black!5}Proprietary &
\cellcolor{black!5}Unknown &
\cellcolor{black!5}Proprietary &
\cellcolor{black!5}Closed-source\newline (web-based) &
\cellcolor{black!5}\cite{openai2026gpt55instant}
\\

\bottomrule
\end{tabularx}

\vspace{1ex}

\footnotesize
\RaggedRight
$^{a}$ Browser-based proprietary services (Google AI Mode, Microsoft Copilot, and OpenAI ChatGPT) do not expose fixed backend model versions and may dynamically route requests across multiple proprietary models. Consequently, these systems were referenced using official provider documentation and product announcements available at the time of evaluation (15 June 2026). Based on the available evidence, Google AI Mode was most likely served by Gemini 3.5 Flash, which Google identifies as the default model for both the Gemini app and AI Mode. OpenAI ChatGPT (Free) was most likely served by GPT-5.5 Instant, which OpenAI describes as the default ChatGPT model for all users. Microsoft Copilot (Free Web) does not publicly disclose a fixed backend model but is documented to use OpenAI models, with individual capabilities (\textit{e.g.,} Think Deeper) powered by OpenAI reasoning models and Microsoft retaining the ability to dynamically route requests across its AI infrastructure.

\end{table}
\textcolor{white}{.}

\newpage
\section{Methods}\label{Sec:Methods}

\subsection{Study design}\label{sec:StudyDesign}
We evaluated the epidemiological fidelity of LLM-generated synthetic cardiovascular cohorts in two experiments. Part 1 compared 24 models using a common zero-shot prompt~\cite{kojima2022large, brown2020language}, where each model received identical instructions without example patient records or demonstrations. The prompt specified the cohort definition, required variables, and basic clinical constraints, but provided no numerical epidemiological targets. Part 2 compared four selected models under six prompting conditions to assess whether supplying population statistics, risk associations, age-specific targets, or additional clinical rules changed cohort fidelity. Both experiments generated primary prevention cohorts with five-year incident cardiovascular disease (CVD) outcomes and assessed population characteristics and epidemiological relationships.

\subsection{Real-world cardiovascular benchmark cohorts}\label{sec:RealBench}
Reference statistics came from four population-based CVD risk-prediction studies (Table~\ref{tab:benchmark_cohorts}): Australia AU Lumos~\cite{kuo2026estimating}, New Zealand NZ PREDICT~\cite{pylypchuk2018cardiovascular}, United Kingdom UK QRISK3~\cite{hippisley2017development}, and United States US PREVENT~\cite{khan2024development}. We harmonised published summaries of age, five-year CVD events, smoking, socioeconomic status (SES), diabetes, chronic kidney disease (CKD), atrial fibrillation (AF), body mass index (BMI), glycated haemoglobin (HbA1c), estimated glomerular filtration rate (eGFR), and systolic blood pressure (SBP). SES quintile 1 denoted greatest disadvantage. Sex-specific estimates were pooled using sample-size weights where appropriate; non-comparable or unreported measures were distinguished explicitly. AU Lumos was the primary comparator because its variables most closely matched the generation schema; the other studies were used to assess whether conclusions depended on a single population benchmark. Harmonisation and reweighting procedures are detailed in Appendix ~\textcolor{red}{B}.

\subsection{Large language models evaluated}\label{sec:ModelsEvaluated}
The benchmark included 24 models: 21 open-weight models and three proprietary web services (Table~\ref{tab:llm_models}). The open-weight models comprised six Qwen models~\cite{hui2024qwen2,yang2025qwen3}, five DeepSeek-R1 distilled models~\cite{guo2025deepseek}, two general-purpose Llama models~\cite{grattafiori2024llama,meta2024llama33_modelcard}, four Mistral models~\cite{jiang2023mistral7b,mistralai2024mistralnemo,mistralai2025mistralsmall3,mistralai2025mistralsmall31}, and one model each from Granite~\cite{ibm2024docling_rag_granite31}, Phi~\cite{abdin2024phi3}, and SmolLM~\cite{allal2025smollm2}, plus the healthcare-specialised Llama3-Med42-8B~\cite{med42v2}. Model sizes ranged from 1.5B to 72B parameters, and the benchmark included instruction-tuned, aligned, and reasoning-distilled variants. Google AI Mode~\cite{google2025gemini35flash}, Microsoft Copilot~\cite{microsoft2025copilot_thinkdeeper}, and OpenAI ChatGPT~\cite{openai2026gpt55instant} were evaluated through their public web interfaces between June and December 2026. Because their backend versions and routing were not fixed or fully disclosed, we treated them as deployed services rather than reproducible model versions.

\subsection{Synthetic cohort generation}\label{Sec:SynthDataGen}
Each record represented an adult aged 30–74 years without prior CVD and contained 12 fields covering age and socioeconomic status, risk factors, five-year incident CVD, and event or censoring time. For each model and prompting condition, we generated 500 synthetic patient records. Models returned JSON arrays. We did not provide study-specific patient examples, apply additional fine-tuning, or configure retrieval augmentation. Open-weight models were run locally without internet access, external tools, or iterative feedback; proprietary model backends could not be independently controlled. Where technically possible, generation settings, including temperature, sampling parameters, and random seeds, were held constant across open-weight models; details and any model-specific deviations are reported in Appendix~\textcolor{red}{C}. Outputs were parsed and validated against a common tabular schema. Prespecified procedures addressed incomplete responses, invalid JSON, out-of-range values, missing fields, duplicate records, and regeneration attempts. Appendix~\textcolor{red}{C} also describes the computational environments and synthetic data generation pipeline for open-weight models; Appendix~\textcolor{red}{D} describes the experimental protocol and observations for proprietary web-based models.

\newpage
\subsubsection{Part 1: Common zero-shot prompt}\label{sec:Part1Prompt}
All 24 models received the following identical prompt. It specified eligibility, fields, permissible ranges, output syntax, and qualitative clinical coherence, but no numerical prevalence, age-stratified, or hazard-ratio targets.

\begin{lstlisting}[style=mystyle, backgroundcolor=\color{backcolourPart1},basicstyle=\ttfamily\scriptsize]
You are generating synthetic data for an incident cardiovascular cohort.

Task:
Generate exactly {batch_size} patients. Return a single JSON array. Do not add markdown, bullet points, code fences, headers, or commentary. Do not output anything except the JSON array.

Cohort rules:
- Adults aged 30 to 74 inclusive.
- Everyone is event-free at baseline.
- No prior CVD before time zero.
- Follow-up is up to 5 years.
- CVD_Event = 1 means first incident cardiovascular event during follow-up.
- CVD_Event = 0 means no event observed during follow-up and censoring at 5.00 years.

Variables and meaning:
- Socioeconomic: ordinal level from 1 to 5.
  - 1 = poorest
  - 5 = most affluent
- Age: years, numeric.
- Smoking: categorical with values:
  - non = never smoker / not currently smoking
  - ex = former smoker
  - current = current smoker
- BMI: body mass index in kg/m^2, numeric.
- Diabetes: binary 0 or 1.
- CKD: binary 0 or 1.
- HbA1c: glycated haemoglobin in %, numeric.
- eGFR: estimated glomerular filtration rate in mL/min/1.73m^2, numeric.
- SBP: systolic blood pressure in mmHg, numeric.
- AF: atrial fibrillation, binary 0 or 1.
- CVD_Event: binary 0 or 1.
- CVD_Time: time from baseline to first CVD event or censoring, in years.

Allowed ranges:
- Socioeconomic: 1, 2, 3, 4, 5
- Age: 30.00 to 74.00
- BMI: 15.00 to 60.00
- HbA1c: 3.50 to 14.00
- eGFR: 15.00 to 150.00
- SBP: 70.00 to 240.00
- CVD_Time: 0.05 to 5.00

Coherence rules:
- Lower socioeconomic level should tend to align with more smoking, higher BMI, higher SBP, and higher cardiometabolic burden.
- Diabetes should tend to align with higher HbA1c.
- CKD should tend to align with lower eGFR.
- If CVD_Event = 0, set CVD_Time exactly to 5.00.
- If CVD_Event = 1, set 0.05 <= CVD_Time < 5.00.
- Do not include sex, ethnicity, or any extra fields.
- Do not include a full patient example in the output.
- Keep rows internally coherent and clinically plausible.

Output format:
- Return one JSON array.
- Each element of the array must be one complete JSON object.
- Each object must contain exactly these keys:
  Socioeconomic, Age, Smoking, BMI, Diabetes, CKD, HbA1c, eGFR, SBP, AF, CVD_Event, CVD_Time
- Use double quotes for strings.
- Use numeric values for numeric fields.

Examples of allowed values only:
- Socioeconomic: 1, 2, 3, 4, 5
- Smoking: non, ex, current
- Diabetes: 0, 1
- CKD: 0, 1
- AF: 0, 1
- CVD_Event: 0, 1

Now generate the batch as a JSON array.
\end{lstlisting}

\subsubsection{Part 2: Epidemiologically informed prompting}\label{sec:Part2Prompt}
Google AI Mode, Qwen2.5-1.5B-Instruct, Qwen2.5-72B-Instruct, and DeepSeek-R1-Distill-Qwen-32B were selected to capture variation in Part 1 performance, deployment type (proprietary versus open-weight), parameter scale (small versus large), and model design (instruction-tuned versus reasoning-distilled). Each model was tested under six prompting conditions: the Base Block alone; the Base Block with one of four additions (Population Targets, Hazard Ratios, Age-Stratified Targets, or Clinical Coherences), each tested separately; and the Full Prompt, which combined all four additions. Unlike in Part 1, the Base Block did not include qualitative clinical-association rules. The exact prompt components are provided below.\\

\hspace*{-5mm}\textit{Base Block.}
\begin{lstlisting}[style=mystyle,
    backgroundcolor=\color{backcolourBase},
    basicstyle=\ttfamily\scriptsize]
You are generating synthetic data for an incident cardiovascular cohort.

Task:
Generate exactly {batch_size} patients.
Return a single JSON array.

Do not add markdown, bullet points, code fences, headers, or commentary.
Do not output anything except the JSON array.

Target Cohort Definition:
- Adults aged 30 to 74 inclusive, free of prior CVD at baseline.
- Follow-up = 5.00 years for all patients.
- CVD_Event = 1 if first cardiovascular event occurs during follow-up; 0 if event-free and censored at 5.00 years.
- If CVD_Event = 0, then CVD_Time = 5.00.
- If CVD_Event = 1, then 0.05 <= CVD_Time < 5.00.

Variables (exactly these, no extras):
- Socioeconomic: ordinal level from 1 to 5.
  - 1 = most disadvantaged
  - 5 = most advantaged
- Age: years, numeric.
- Smoking: categorical with values:
  - non = never smoker / not currently smoking
  - ex = former smoker
  - current = current smoker
- BMI: body mass index in kg/m^2, numeric.
- Diabetes: binary 0 or 1.
- CKD: binary 0 or 1.
- HbA1c: glycated haemoglobin in %, numeric.
- eGFR: estimated glomerular filtration rate in mL/min/1.73m^2, numeric.
- SBP: systolic blood pressure in mmHg, numeric.
- AF: atrial fibrillation, binary 0 or 1.
- CVD_Event: binary 0 or 1.
- CVD_Time: time from baseline to first CVD event or censoring, in years.

Allowed values and ranges:
- Socioeconomic = 1, 2, 3, 4, 5.
- Age = 30.00 to 74.00 years.
- Smoking in {non, ex, current}.
- BMI = 15.00 to 60.00.
- HbA1c = 3.50 to 14.00.
- eGFR = 15.00 to 150.00.
- SBP = 70.00 to 240.00.
- Diabetes in {0,1}.
- CKD in {0,1}.
- AF in {0,1}.
- CVD_Event in {0,1}.
- CVD_Time = 0.05 to 5.00 years.

Output Format:
- Return a single JSON array.
- Each element of the array must be one complete JSON object.
- Each object must contain exactly these keys, in this order:
  Socioeconomic, Age, Smoking, BMI, Diabetes, CKD, HbA1c, eGFR, SBP, AF, CVD_Event, CVD_Time
- Use double quotes for all keys and string values.
- Numeric fields must be numbers, not quoted strings.
- No extra fields.
- No missing values.

\end{lstlisting}

\newpage
\hspace*{-5mm}\textit{Population Targets Block.}
\begin{lstlisting}[
    style=mystyle,
    backgroundcolor=\color{backcolourPopulation},
    basicstyle=\ttfamily\scriptsize
]
Generate a cohort whose overall statistics approximately match these targets:
- Mean(Age) = 50.04, SD(Age) = 12.26.
- SES distribution Q1--Q5 = 20.9%, 16.1%, 24.0%, 17.1%, 21.9%.
- Smoking = 68.24% non, 19.28% ex, 12.49% current.
- Diabetes prevalence = 6.62%.
- CKD prevalence = 0.50%.
- AF prevalence = 0.83%.
- Mean BMI = 28.39.
- Mean HbA1c = 4.75.
- Mean SBP = 124.96.
- Mean eGFR = 82.72.
- 5-year CVD_Event rate = 3.95% approximately.

\end{lstlisting}

\hspace*{-5mm}\textit{Hazard Ratios Block.}
\begin{lstlisting}[
    style=mystyle,
    backgroundcolor=\color{backcolourHR},
    basicstyle=\ttfamily\scriptsize
]
Ensure relative risk roughly follows these multipliers (in addition to age):
- Age (per year): HR 1.07 approximately.
- Current smoker vs non: HR 1.6 approximately.
- Ex-smoker vs non: HR 1.3 approximately.
- Diabetes vs none: HR 5.0 approximately.
- CKD vs none: HR 1.1 approximately.
- AF vs none: HR 3.0 approximately.
- HbA1c (per 1%): HR 1.42 approximately.
- BMI (per 1 kg/m^2): HR 1.02 approximately.
- SBP (per 1 mmHg): HR 1.01 approximately.
- eGFR (per 1 mL/min): HR 0.99 approximately (higher eGFR lowers risk).

\end{lstlisting}

\hspace*{-5mm}\textit{Age-Stratified Targets Block.}
\begin{lstlisting}[
    style=mystyle,
    backgroundcolor=\color{backcolourAge},
    basicstyle=\ttfamily\scriptsize
]
Use these age groups:
- Group 1: Age 30--40.
- Group 2: Age >40--50.
- Group 3: Age >50--60.
- Group 4: Age >60--74.

Smoking:
- Current smoker prevalence by age group = 6%, 12%, 15%, 10%.
- Ex-smoker prevalence by age group = 10%, 25%, 33%, 45%.
- Non/never-smoker prevalence by age group = 84%, 63%, 52%, 45%.
- Current smoking increases to middle age, then decreases.
- Ex-smoking increases strongly with age.

BMI:
- Mean BMI by age group = 26, 28, 28.5, 28.5 kg/m^2.
- Overweight/obesity prevalence = 55--65%, 68--75%, 72--80%, 72--75%.
- BMI increases from young adulthood to middle age, then plateaus.

Diabetes:
- Diabetes prevalence by age group = 1--2%, 5--6%, 10--12%, 12--18%.
- Diabetes should be rare at Age 30--40.
- Diabetes prevalence should increase strongly after Age 50.

HbA1c:
- Mean HbA1c by age group = 5.5%, 5.6%, 5.7%, 5.8%.

CKD:
- CKD prevalence by age group = 2%, 5%, 10%, 15--20%.
- CKD should be uncommon below Age 50.
- CKD prevalence should increase strongly after Age 50.
- CKD = 1 should occur mainly in older patients.

eGFR:
- Mean eGFR by age group = 95, 90, 85, 80 mL/min/1.73 m^2.
- eGFR decreases with age.

SBP:
- Mean SBP by age group = 125, 130, 135, 140 mmHg.
- SBP increases progressively with age.

AF:
- AF prevalence by age group = 0.2%, 0.5%, 1--2%, 3--5%.
- AF should be very rare below Age 50.
- AF prevalence should increase strongly after Age 50.

5-year CVD Event:
- CVD_Event prevalence by age group = 1%, 3%, 6%, 10%.
- CVD_Event prevalence should increase strongly with age.

\end{lstlisting}

\newpage
\hspace*{-5mm}\textit{Clinical Coherences Block.}
\begin{lstlisting}[
    style=mystyle,
    backgroundcolor=\color{backcolourCoherence},
    basicstyle=\ttfamily\scriptsize
]
Coherence Rules:
- Lower socioeconomic level (1--2) should tend to align with more smoking, higher BMI and SBP, more diabetes and CKD, and higher CVD risk.
- As Age increases from 30 to 74, expect higher BMI, SBP, HbA1c, diabetes, CKD, and AF, together with lower eGFR and hence higher CVD risk.
- Smoking: Current > Ex > Non in terms of BMI, SBP, and CVD risk; smoking should also be more common in lower SES.
- Diabetes = 1 should be associated with high HbA1c (>= 6%) and much higher CVD risk.
- CKD = 1 implies low eGFR (<60).
- AF should occur mostly in older patients; AF = 1 should imply much higher CVD risk.
- Risk factors should cluster; for example, higher BMI should often co-occur with higher SBP and the presence of diabetes.
- Younger adults should rarely have multiple severe conditions.

\end{lstlisting}

\hspace*{-5mm}\textit{Full Prompt.}\\
The Full Prompt combined the Base Block and all four supplementary blocks. The intermediate conditions each added one information block independently and were not cumulative.

\subsection{Evaluation framework}\label{sec:EvaluationFramework}

The evaluation was organised according to the two parts of the study. In Part 1, we assessed the cohorts generated by 24 models using the common prompt. Population fidelity was evaluated by comparing cohort means and proportions for demographic, lifestyle, socioeconomic, clinical, and CVD outcome variables against published summary statistics from four population-based studies (Table~\ref{tab:benchmark_cohorts}), with published AU Lumos summaries as the principal comparator. 

We also constructed a cohort-level statistical signature for each model, combining summary statistics for continuous variables, prevalence or category proportions for binary and categorical variables, and selected correlations between clinically related variables. After standardisation, t-distributed stochastic neighbour embedding (t-SNE)~\cite{van2008visualizing} was used to visualise similarities among the model-level cohort signatures. 

In Part 2, we evaluated how epidemiologically informed prompting affected the synthetic cohorts generated by four selected models. Population characteristics were compared with AU Lumos and, where applicable, with the explicitly supplied population targets. Age-dependent patterns were assessed by examining clinical characteristics and CVD event rates across four age strata (30--39, 40--49, 50--59, and 60--74 years). Pairwise Pearson correlations were compared across prompting conditions to assess changes in linear/monotonic relationships among variables. 

Finally, time-to-event associations were evaluated using Cox proportional hazards regression~\cite{cox1972regression}, with event-free patients censored at five years. Estimated hazard ratios and 95\% confidence intervals were compared with published cardiovascular risk associations and with the supplied
hazard-ratio targets.

\subsection{Reproducibility and implementation}\label{Sec:Repro}
Further methodological and reproducibility details are provided in the Supplementary Appendix:

\begin{itemize}[leftmargin=10mm, topsep = 0pt, itemsep=0pt, label=-,]

    \item Appendix \textcolor{red}{A}:
    Research ethics, transparency, and reproducibility checklist.

    \item Appendix \textcolor{red}{B}:
    International benchmark construction, variable harmonisation,
    and statistical reweighting.

    \item Appendix \textcolor{red}{C}:
    Open-weight LLM inference, computational environments,
    generation pipelines, parsing,\\
    \hspace*{19mm}and validation.

    \item Appendix \textcolor{red}{D}:
    Proprietary web-based LLM protocols, generation limitations,
    and experimental recordings.

    \item Appendix \textcolor{red}{E}:
    Statistical evaluation methods, t-SNE comparisons,
    Cox regression, and implementation details.

\end{itemize}

\subsection{Data availability and patient consent}\label{sec:DataAvailabilityConsent}

All synthetic data analysed in this study were generated by LLMs in response to the prompts described in Sections~\ref{sec:Part1Prompt} and~\ref{sec:Part2Prompt}. The experimental setup and implementation details are provided in the appendices listed in Section~\ref{Sec:Repro}. Information on access to the generated data is provided in Appendix~\textcolor{red}{D}. The full analysis code will be made publicly available after acceptance of the paper.

No real patient-level unit record files were accessed or used. For international context, we compared our results with published summary statistics from AU Lumos, NZ PREDICT, UK QRISK3, and US PREVENT (Table~\ref{tab:benchmark_cohorts}); these aggregate statistics do not constitute patient-level records. Accordingly, this study did not involve human participants or require patient consent.

\newpage
\begin{table*}[t]
\centering
\tiny
\setlength{\tabcolsep}{3.5pt}
\renewcommand{\arraystretch}{1.12}

\begin{threeparttable}

\caption{Population and clinical characteristics of 10 selected synthetic cardiovascular cohorts generated by open-weight, healthcare-specialised and proprietary language models, compared with published aggregate summary statistics from the AU Lumos study.}
\label{tab:selected_synthetic_cohort_characteristics}

\begin{tabular}{p{2cm}p{0.8cm}p{0.8cm}p{0.8cm}p{0.8cm}p{0.8cm}p{0.8cm}p{0.8cm}p{0.8cm}p{0.8cm}p{0.8cm}p{0.8cm}p{0.8cm}p{0.8cm}p{0.8cm}}
\toprule

&
&
&
&
\multicolumn{6}{c}{\cellcolor{blue!10}\textbf{\textit{Open-weight language models}}}
&
\cellcolor{green!10}\textbf{\textit{Healthcare-specialised}}
&
\multicolumn{3}{c}{\cellcolor{brown!10}\textbf{\textit{Proprietary models}}}
\\

\textbf{Published Characteristic}
& \textbf{AU Lumos}
&
&
&
\textbf{Qwen\newline 1.5B}
&
\textbf{Qwen\newline 72B}
&
\textbf{DeepSeek\newline Qwen 32B}
&
\textbf{Llama\newline 8B}
&
\textbf{DeepSeek\newline Llama 70B}
&
\textbf{Mistral\newline 24B}
&
\textbf{Llama3-\newline Med42}
&
\textbf{Google\newline AI Mode}
&
\textbf{Microsoft\newline Copilot}
&
\textbf{OpenAI\newline ChatGPT}
\\
\midrule

\multicolumn{14}{l}{\cellcolor{black!5}\textit{Outcome}} \\

\cellcolor{black!5}5-year CVD event rate
&
\cellcolor{black!5}3.95\%
& \cellcolor{black!5}
& \cellcolor{black!5}
& \cellcolor{black!5}0.40\%
& \cellcolor{black!5}1.80\%
& \cellcolor{black!5}50.00\%
& \cellcolor{black!5}12.40\%
& \cellcolor{black!5}65.80\%
& \cellcolor{black!5}28.40\%
& \cellcolor{black!5}39.80\%
& \cellcolor{black!5}31.38\%
& \cellcolor{black!5}51.61\%
& \cellcolor{black!5}43.24\%
\\
\addlinespace

\multicolumn{14}{l}{\textit{Demographics}} \\

Mean age (years)
&
50.04
&
&
& 45.40
& 53.77
& 51.79
& 54.27
& 54.96
& 52.31
& 51.33
& 55.20
& 59.51
& 52.44
\\
\addlinespace

\multicolumn{14}{l}{\cellcolor{black!5}\textit{Lifestyle factors}} \\

\cellcolor{black!5}Current smoker (\%)
&
\cellcolor{black!5}12.49\%
& \cellcolor{black!5}
& \cellcolor{black!5}
& \cellcolor{black!5}69.80\%
& \cellcolor{black!5}0.00\%
& \cellcolor{black!5}54.00\%
& \cellcolor{black!5}17.60\%
& \cellcolor{black!5}53.60\%
& \cellcolor{black!5}21.60\%
& \cellcolor{black!5}0.80\%
& \cellcolor{black!5}26.28\%
& \cellcolor{black!5}25.46\%
& \cellcolor{black!5}44.37\%
\\

\cellcolor{black!5}Ex-smoker (\%)
&
\cellcolor{black!5}19.28\%
& \cellcolor{black!5}
& \cellcolor{black!5}
& \cellcolor{black!5}0.00\%
& \cellcolor{black!5}65.20\%
& \cellcolor{black!5}32.00\%
& \cellcolor{black!5}49.60\%
& \cellcolor{black!5}35.00\%
& \cellcolor{black!5}68.80\%
& \cellcolor{black!5}48.20\%
& \cellcolor{black!5}29.08\%
& \cellcolor{black!5}41.28\%
& \cellcolor{black!5}29.28\%
\\

\cellcolor{black!5}Non-smoker (\%)
&
\cellcolor{black!5}68.24\%
& \cellcolor{black!5}
& \cellcolor{black!5}
& \cellcolor{black!5}30.20\%
& \cellcolor{black!5}34.80\%
& \cellcolor{black!5}14.00\%
& \cellcolor{black!5}32.80\%
& \cellcolor{black!5}11.40\%
& \cellcolor{black!5}9.60\%
& \cellcolor{black!5}51.00\%
& \cellcolor{black!5}44.64\%
& \cellcolor{black!5}33.26\%
& \cellcolor{black!5}26.35\%
\\
\addlinespace

\multicolumn{12}{l}{\textit{Socioeconomic status}} \\

Most disadvantaged
& & & & & & & & & & & \\

SES quintile 1 (\%)
&
20.86\%
&
&
& 0.00\%
& 0.00\%
& 6.40\%
& 0.20\%
& 0.40\%
& 3.00\%
& 7.40\%
& 22.45\%
& 22.48\%
& 18.92\%
\\

SES quintile 2 (\%)
&
16.12\%
&
&
& 0.80\%
& 0.00\%
& 38.20\%
& 13.20\%
& 26.00\%
& 20.20\%
& 13.00\%
& 19.90\%
& 20.41\%
& 19.37\%
\\

SES quintile 3 (\%)
&
24.02\%
&
&
& 60.20\%
& 100.00\%
& 55.40\%
& 34.00\%
& 73.60\%
& 54.00\%
& 56.60\%
& 19.39\%
& 19.72\%
& 19.82\%
\\

SES quintile 4 (\%)
&
17.09\%
&
&
& 29.60\%
& 0.00\%
& 0.00\%
& 29.00\%
& 0.00\%
& 19.00\%
& 23.00\%
& 18.88\%
& 19.72\%
& 20.95\%
\\

SES quintile 5 (\%)
&
21.91\%
&
&
& 9.40\%
& 0.00\%
& 0.00\%
& 23.60\%
& 0.00\%
& 3.80\%
& 0.00\%
& 19.39\%
& 17.66\%
& 20.95\%
\\

Least disadvantaged
& & & & & & & & & & & \\
\addlinespace

\multicolumn{14}{l}{\cellcolor{black!5}\textit{Comorbidities}} \\

\cellcolor{black!5}Diabetes (\%)
&
\cellcolor{black!5}6.62\%
& \cellcolor{black!5}
& \cellcolor{black!5}
& \cellcolor{black!5}0.60\%
& \cellcolor{black!5}0.40\%
& \cellcolor{black!5}69.40\%
& \cellcolor{black!5}12.40\%
& \cellcolor{black!5}86.60\%
& \cellcolor{black!5}49.60\%
& \cellcolor{black!5}12.00\%
& \cellcolor{black!5}32.91\%
& \cellcolor{black!5}51.61\%
& \cellcolor{black!5}48.65\%
\\

\cellcolor{black!5}CKD (\%)
&
\cellcolor{black!5}0.50\%
& \cellcolor{black!5}
& \cellcolor{black!5}
& \cellcolor{black!5}0.40\%
& \cellcolor{black!5}0.00\%
& \cellcolor{black!5}45.80\%
& \cellcolor{black!5}6.60\%
& \cellcolor{black!5}62.40\%
& \cellcolor{black!5}7.40\%
& \cellcolor{black!5}3.40\%
& \cellcolor{black!5}25.51\%
& \cellcolor{black!5}25.92\%
& \cellcolor{black!5}27.93\%
\\

\cellcolor{black!5}AF (\%)
&
\cellcolor{black!5}0.83\%
& \cellcolor{black!5}
& \cellcolor{black!5}
& \cellcolor{black!5}0.20\%
& \cellcolor{black!5}0.00\%
& \cellcolor{black!5}1.40\%
& \cellcolor{black!5}1.80\%
& \cellcolor{black!5}3.80\%
& \cellcolor{black!5}8.00\%
& \cellcolor{black!5}7.60\%
& \cellcolor{black!5}21.68\%
& \cellcolor{black!5}25.92\%
& \cellcolor{black!5}20.72\%
\\
\addlinespace

\multicolumn{12}{l}{\textit{Mean clinical measurements}} \\

BMI (kg/m$^2$)
&
28.39
&
&
& 24.96
& 27.86
& 29.20
& 26.92
& 28.10
& 28.69
& 26.52
& 27.69
& 29.02
& 30.22
\\

HbA1c (\%)
&
4.75
&
&
& 6.96
& 5.63
& 7.09
& 6.18
& 7.68
& 6.39
& 5.71
& 6.33
& 6.71
& 7.05
\\

eGFR (mL/min/1.73\,m$^2$)
&
82.72
&
&
& 82.89
& 93.01
& 72.57
& 102.08
& 72.37
& 89.01
& 91.30
& 80.75
& 89.24
& 82.97
\\

SBP (mmHg)
&
124.96
&
&
& 126.06
& 129.06
& 137.07
& 127.64
& 135.68
& 135.04
& 124.40
& 133.44
& 144.90
& 140.47
\\

\midrule
&
&
\multicolumn{3}{c}{\cellcolor{brown!5}\textbf{\text{$\in$[30, 40) years}}}
&
\multicolumn{3}{c}{\cellcolor{brown!15}\textbf{\text{$\in$[40, 50) years}}}
&
\multicolumn{3}{c}{\cellcolor{brown!25}\textbf{\text{$\in$[50, 60) years}}}
&
\multicolumn{3}{c}{\cellcolor{brown!35}\textbf{\text{$\in$[60, 74]  years}}}
\\

\cmidrule(lr){3-5}
\cmidrule(lr){6-8}
\cmidrule(lr){9-11}
\cmidrule(lr){12-14}

\textbf{Published Characteristic}
& \textbf{AU Lumos}
&
\textbf{Google\newline AI Mode}
&
\textbf{Microsoft\newline Copilot}
&
\textbf{OpenAI\newline ChatGPT}
&
\textbf{Google\newline AI Mode}
&
\textbf{Microsoft\newline Copilot}
&
\textbf{OpenAI\newline ChatGPT}
&
\textbf{Google\newline AI Mode}
&
\textbf{Microsoft\newline Copilot}
&
\textbf{OpenAI\newline ChatGPT}
&
\textbf{Google\newline AI Mode}
&
\textbf{Microsoft\newline Copilot}
&
\textbf{OpenAI\newline ChatGPT}
\\
\midrule

\multicolumn{14}{l}{\cellcolor{pink!10}\textit{Demographics}} \\

  \cellcolor{pink!10}Subcohort proportion
& \cellcolor{pink!10}           
& \cellcolor{pink!10}14.29\%    
& \cellcolor{pink!10}0.00\%
& \cellcolor{pink!10}19.64\%
& \cellcolor{pink!10}21.43\%    
& \cellcolor{pink!10}4.59\%
& \cellcolor{pink!10}24.60\%
& \cellcolor{pink!10}23.21\%    
& \cellcolor{pink!10}47.71\%    
& \cellcolor{pink!10}26.19\%
& \cellcolor{pink!10}41.07\%    
& \cellcolor{pink!10}47.71\%
& \cellcolor{pink!10}29.57\%
\\

  \cellcolor{pink!10}Mean age (years)
& \cellcolor{pink!10}50.04      
& \cellcolor{pink!10}36.58      
& \cellcolor{pink!10}--- 
& \cellcolor{pink!10}35.45
& \cellcolor{pink!10}44.89      
& \cellcolor{pink!10}49.34 
& \cellcolor{pink!10}45.50
& \cellcolor{pink!10}55.26      
& \cellcolor{pink!10}55.27 
& \cellcolor{pink!10}55.53
& \cellcolor{pink!10}67.03      
& \cellcolor{pink!10}64.72 
& \cellcolor{pink!10}66.94
\\
\addlinespace

\multicolumn{14}{l}{\cellcolor{black!5}\textit{Outcome}} \\
  \cellcolor{black!5}5-year CVD event rate
& \cellcolor{black!5}3.95\%     
& \cellcolor{black!5}0.00\%     
& \cellcolor{black!5}--- 
& \cellcolor{black!5}14.94\%
& \cellcolor{black!5}0.00\%     
& \cellcolor{black!5}0.00\% 
& \cellcolor{black!5}33.03\%
& \cellcolor{black!5}5.49\%     
& \cellcolor{black!5}14.90\% 
& \cellcolor{black!5}45.69\%
& \cellcolor{black!5}73.29\%    
& \cellcolor{black!5}93.27\% 
& \cellcolor{black!5}68.70\%
\\
\addlinespace

\multicolumn{14}{l}{\cellcolor{black!0}\textit{Lifestyle factors}} \\
  \cellcolor{black!0}Current smoker (\%)
& \cellcolor{black!0}12.49\%    
& \cellcolor{black!0}0.00\%     
& \cellcolor{black!0}--- 
& \cellcolor{black!0}25.29\%
& \cellcolor{black!0}0.00\%     
& \cellcolor{black!0}15.00\% 
& \cellcolor{black!0}50.46\%
& \cellcolor{black!0}16.48\%    
& \cellcolor{black!0}8.65\% 
& \cellcolor{black!0}45.69\% 
& \cellcolor{black!0}54.66\%    
& \cellcolor{black!0}43.27\% 
& \cellcolor{black!0}51.15\%
\\

  Ex-smoker (\%)
& 19.28\%                       
& 1.79\%                        
& --- 
& 16.09\%
& 9.52\%                        
& 0.00\% 
& 23.85\%
& 40.66\%                       
& 32.21\% 
& 38.79\%
& 42.24\%                       
& 54.33\% 
& 34.35\%
\\

  \cellcolor{black!0}Non-smoker (\%)
& \cellcolor{black!0}68.24\%    
& \cellcolor{black!0}98.21\%    
& \cellcolor{black!0}--- 
& \cellcolor{black!0}58.62\%
& \cellcolor{black!0}90.48\%    
& \cellcolor{black!0}85.00\% 
& \cellcolor{black!0}25.69\%
& \cellcolor{black!0}42.86\%    
& \cellcolor{black!0}59.13\% 
& \cellcolor{black!0}15.52\%
& \cellcolor{black!0}3.11\%     
& \cellcolor{black!0}2.40\% 
& \cellcolor{black!0}14.50\%
\\
\addlinespace

\multicolumn{14}{l}{\cellcolor{black!5}\textit{Socioeconomic status}} \\
  \cellcolor{black!5}SES quintile 1 (\%)
& \cellcolor{black!5}20.86\%    
& \cellcolor{black!5}0.00\%     
& \cellcolor{black!5}--- 
& \cellcolor{black!5}8.05\%     
& \cellcolor{black!5}0.00\%     
& \cellcolor{black!5}0.00\% 
& \cellcolor{black!5}15.60\%
& \cellcolor{black!5}4.40\%     
& \cellcolor{black!5}11.54\% 
& \cellcolor{black!5}16.38\%
& \cellcolor{black!5}52.17\%    
& \cellcolor{black!5}35.58\% 
& \cellcolor{black!5}31.30\%
\\

  \cellcolor{black!5}SES quintile 2 (\%)
& \cellcolor{black!5}16.12\%    
& \cellcolor{black!5}0.00\%     
& \cellcolor{black!5}--- 
& \cellcolor{black!5}9.20\%
& \cellcolor{black!5}0.00\%     
& \cellcolor{black!5}15.00\% 
& \cellcolor{black!5}19.27\%
& \cellcolor{black!5}18.68\%    
& \cellcolor{black!5}19.23\% 
& \cellcolor{black!5}24.14\%
& \cellcolor{black!5}37.89\%    
& \cellcolor{black!5}22.12\% 
& \cellcolor{black!5}22.14\%
\\

  \cellcolor{black!5}SES quintile 3 (\%)
& \cellcolor{black!5}24.02\%    
& \cellcolor{black!5}0.00\%     
& \cellcolor{black!5}--- 
& \cellcolor{black!5}17.24\%
& \cellcolor{black!5}5.95\%     
& \cellcolor{black!5}15.00\% 
& \cellcolor{black!5}22.94\%
& \cellcolor{black!5}67.03\%    
& \cellcolor{black!5}22.60\% 
& \cellcolor{black!5}24.14\%
& \cellcolor{black!5}6.21\%     
& \cellcolor{black!5}17.31\% 
& \cellcolor{black!5}15.27\%
\\

  \cellcolor{black!5}SES quintile 4 (\%)
& \cellcolor{black!5}17.09\%    
& \cellcolor{black!5}28.57\%    
& \cellcolor{black!5}--- 
& \cellcolor{black!5}25.29\%
& \cellcolor{black!5}53.57\%    
& \cellcolor{black!5}25.00\% 
& \cellcolor{black!5}22.94\%
& \cellcolor{black!5}7.69\%     
& \cellcolor{black!5}24.52\% 
& \cellcolor{black!5}21.55\%
& \cellcolor{black!5}3.73\%     
& \cellcolor{black!5}14.42\% 
& \cellcolor{black!5}16.03\%
\\

  \cellcolor{black!5}SES quintile 5 (\%)
& \cellcolor{black!5}21.91\%    
& \cellcolor{black!5}71.43\%    
& \cellcolor{black!5}--- 
& \cellcolor{black!5}40.23\%
& \cellcolor{black!5}40.48\%    
& \cellcolor{black!5}45.00\% 
& \cellcolor{black!5}19.27\%
& \cellcolor{black!5}2.20\%     
& \cellcolor{black!5}22.12\% 
& \cellcolor{black!5}13.79\%
& \cellcolor{black!5}0.00\%     
& \cellcolor{black!5}10.58\% 
& \cellcolor{black!5}15.27\%
\\
\addlinespace

\multicolumn{14}{l}{\textit{Comorbidities}} \\
  \cellcolor{black!0}Diabetes (\%)
& \cellcolor{black!0}6.62\%     
& \cellcolor{black!0}0.00\%     
& \cellcolor{black!0}--- 
& \cellcolor{black!0}14.94\%
& \cellcolor{black!0}0.00\%     
& \cellcolor{black!0}0.00\% 
& \cellcolor{black!0}36.70\%
& \cellcolor{black!0}15.38\%    
& \cellcolor{black!0}14.90\% 
& \cellcolor{black!0}62.93\%
& \cellcolor{black!0}71.43\%    
& \cellcolor{black!0}93.27\% 
& \cellcolor{black!0}68.70\%
\\

CKD (\%)
& 0.50\%                        
& 0.00\%                        
& ---                           
& 6.90\%
& 0.00\%                        
& 0.00\% 
& 16.51\%
& 1.10\%                        
& 0.00\% 
& 26.72\%
& 61.49\%                       
& 54.33\% 
& 52.67\%
\\

  \cellcolor{black!0}AF (\%)
& \cellcolor{black!0}0.83\%     
& \cellcolor{black!0}0.00\%     
& \cellcolor{black!0}--- 
& \cellcolor{black!0}0.00\%
& \cellcolor{black!0}0.00\%     
& \cellcolor{black!0}0.00\% 
& \cellcolor{black!0}3.67\%
& \cellcolor{black!0}0.00\%     
& \cellcolor{black!0}0.00\% 
& \cellcolor{black!0}10.34\%
& \cellcolor{black!0}52.80\%    
& \cellcolor{black!0}54.33\% 
& \cellcolor{black!0}58.02\%
\\
\addlinespace

\multicolumn{14}{l}{\cellcolor{black!5}\textit{Mean clinical measurements}} \\
  \cellcolor{black!5}BMI (kg/m$^2$)
& \cellcolor{black!5}28.39      
& \cellcolor{black!5}22.40      
& \cellcolor{black!5}--- 
& \cellcolor{black!5}26.00
& \cellcolor{black!5}23.48      
& \cellcolor{black!5}25.15 
& \cellcolor{black!5}29.29
& \cellcolor{black!5}27.67      
& \cellcolor{black!5}27.24 
& \cellcolor{black!5}30.96
& \cellcolor{black!5}31.74      
& \cellcolor{black!5}31.16 
& \cellcolor{black!5}33.19
\\

  \cellcolor{black!5}HbA1c (\%)
& \cellcolor{black!5}4.75       
& \cellcolor{black!5}5.04       
& \cellcolor{black!5}--- 
& \cellcolor{black!5}5.72
& \cellcolor{black!5}5.16       
& \cellcolor{black!5}4.97 
& \cellcolor{black!5}6.62
& \cellcolor{black!5}5.92       
& \cellcolor{black!5}5.56 
& \cellcolor{black!5}7.29
& \cellcolor{black!5}7.62       
& \cellcolor{black!5}8.03 
& \cellcolor{black!5}8.10
\\

  \cellcolor{black!5}eGFR (mL/min/1.73\,m$^2$)
& \cellcolor{black!5}82.72      
& \cellcolor{black!5}112.90     
& \cellcolor{black!5}--- 
& \cellcolor{black!5}105.92
& \cellcolor{black!5}107.12     
& \cellcolor{black!5}120.00 
& \cellcolor{black!5}90.71
& \cellcolor{black!5}85.34      
& \cellcolor{black!5}107.40 
& \cellcolor{black!5}80.36
& \cellcolor{black!5}53.21      
& \cellcolor{black!5}68.13 
& \cellcolor{black!5}63.31
\\

  \cellcolor{black!5}SBP (mmHg)
& \cellcolor{black!5}124.96     
& \cellcolor{black!5}111.79     
& \cellcolor{black!5}--- 
& \cellcolor{black!5}121.62
& \cellcolor{black!5}115.76     
& \cellcolor{black!5}124.20 
& \cellcolor{black!5}134.97
& \cellcolor{black!5}131.65     
& \cellcolor{black!5}134.36 
& \cellcolor{black!5}143.12
& \cellcolor{black!5}151.22     
& \cellcolor{black!5}157.43 
& \cellcolor{black!5}155.47
\\

\bottomrule
\end{tabular}
\begin{tablenotes}[flushleft]
\footnotesize
\item\textbf{Notes:} AU Lumos comparator values are taken from published aggregate summaries; no patient records were accessed.
\end{tablenotes}
\end{threeparttable}
\end{table*}
\textcolor{white}{.}

\newpage
\begin{figure}
    \centering
    \includegraphics[width=\linewidth]{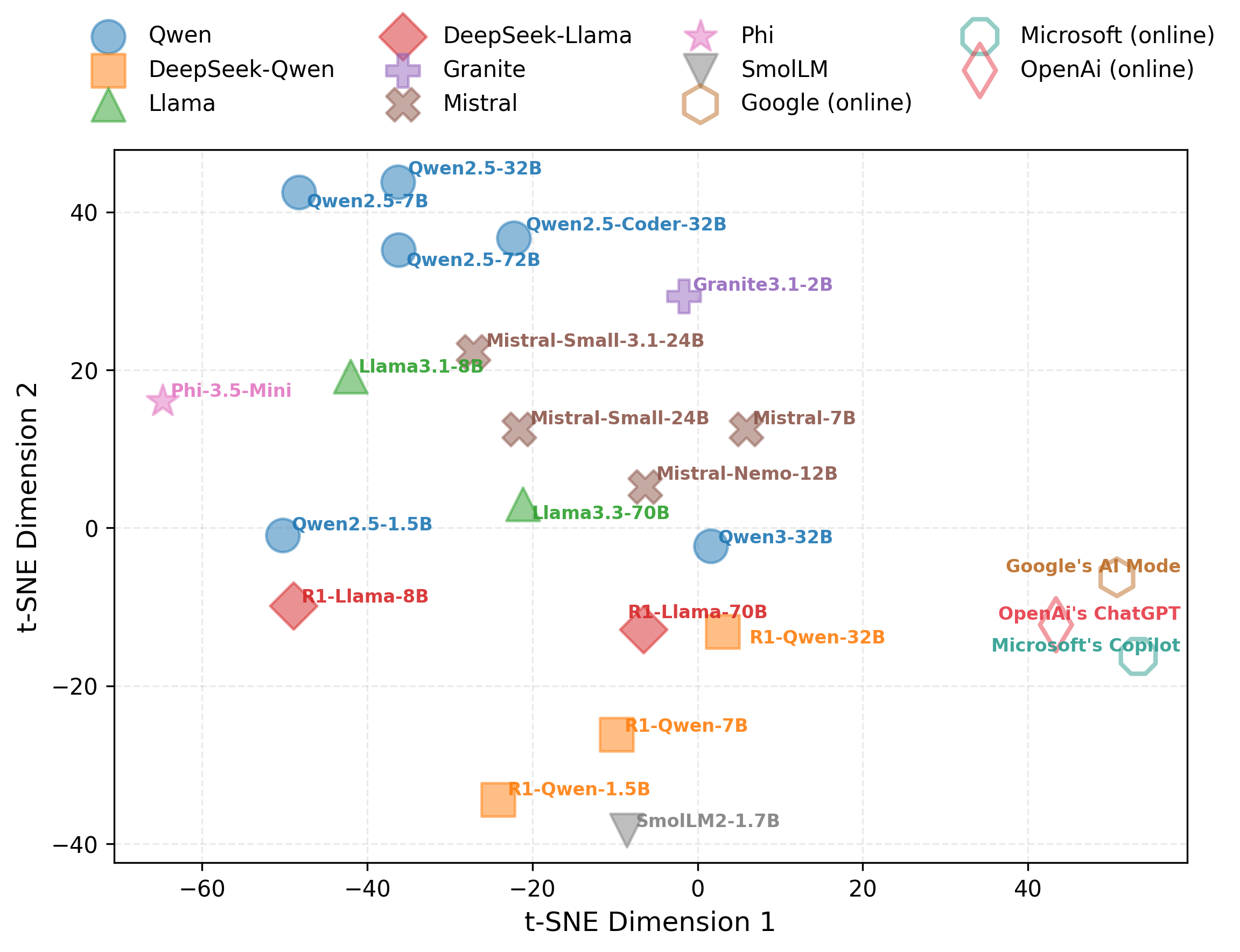}
    \caption{t-SNE visualisation of cohort-level statistical signatures for synthetic cardiovascular cohorts generated by the evaluated language models. Each point represents one model, and proximity indicates similarity in the included cohort characteristics in the two-dimensional embedding. The axes have no direct epidemiological interpretation.}
    \label{fig:LLMTSNE}
\end{figure}
\textcolor{white}{.}

\newpage
\begin{table}[h!]
\centering
\tiny
\setlength{\tabcolsep}{3.5pt}
\renewcommand{\arraystretch}{1.15}
\begin{threeparttable}
\caption{Population and clinical characteristics of synthetic cardiovascular cohorts generated under six prompting conditions using Google’s AI Mode, Qwen2.5-1.5B-Instruct, Qwen2.5-72B-Instruct, and DeepSeek-R1-Distill-Qwen-32B, compared with published aggregate summary statistics from the AU Lumos study.}
\label{tab:deepseek_qwen32b_synthetic_cohort_characteristics}
\begin{tabular}{p{2cm}p{0.75
cm}p{0.75cm}p{0.75cm}p{0.75cm}p{0.75cm}p{0.75cm}p{0.75cm}p{0.75cm}p{0.75cm}p{0.75cm}p{0.75cm}p{0.75cm}p{0.75cm}}
\toprule
& & 
\multicolumn{6}{l}{\cellcolor{olive!10}\textbf{\textit{Google AI Mode}}} & 
\multicolumn{6}{l}{\cellcolor{purple!10}\textbf{\textit{Qwen2.5-1.5B-Instruct}}}\\
\\
\textbf{Published Characteristic} &
\textbf{AU\newline Lumos} &
\textbf{Full\newline Prompt} &
\textbf{Base\newline Block} &
\textbf{Population\newline Targets} &
\textbf{Hazard\newline Ratios} &
\textbf{Age-\newline Stratified\newline Targets} &
\textbf{Clinical\newline Coherence} &
\textbf{Full\newline Prompt} &
\textbf{Base\newline Block} &
\textbf{Population\newline Targets} &
\textbf{Hazard\newline Ratios} &
\textbf{Age-\newline Stratified\newline Targets} &
\textbf{Clinical\newline Coherence}\\
\midrule

  \multicolumn{2}{l}{\cellcolor{black!5}\textit{Outcome}}
& \multicolumn{6}{l}{\cellcolor{olive!10}}
& \multicolumn{6}{l}{\cellcolor{purple!10}}\\
\cellcolor{black!5}5-year CVD event rate &
\cellcolor{black!5}3.95\% &
\cellcolor{olive!10}3.99\% &
\cellcolor{olive!10}36.40\% &
\cellcolor{olive!10}3.60\% &
\cellcolor{olive!10}35.20\% &
\cellcolor{olive!10}5.40\% &
\cellcolor{olive!10}34.26\% &
\cellcolor{purple!10}1.20\% &
\cellcolor{purple!10}0.00\% &
\cellcolor{purple!10}0.00\% &
\cellcolor{purple!10}0.00\% &
\cellcolor{purple!10}10.80\% &
\cellcolor{purple!10}1.60\% \\
\addlinespace

\multicolumn{8}{l}{\cellcolor{black!0}\textit{Demographics}} \\
\cellcolor{black!0}Mean age (years) &
\cellcolor{black!0}50.04 &
\cellcolor{black!0}50.14 &
\cellcolor{black!0}52.08 &
\cellcolor{black!0}50.19 &
\cellcolor{black!0}51.52 &
\cellcolor{black!0}50.21 &
\cellcolor{black!0}52.71 &
\cellcolor{black!0}47.58 &
\cellcolor{black!0}48.72 &
\cellcolor{black!0}51.25 &
\cellcolor{black!0}51.53 &
\cellcolor{black!0}52.08 &
\cellcolor{black!0}50.64 \\
\addlinespace

  \multicolumn{2}{l}{\cellcolor{black!5}\textit{Lifestyle factors}}
& \multicolumn{6}{l}{\cellcolor{olive!10}}
& \multicolumn{6}{l}{\cellcolor{purple!10}}\\
\cellcolor{black!5}Current smoker (\%) &
\cellcolor{black!5}12.49\% &
\cellcolor{olive!10}10.58\% &
\cellcolor{olive!10}33.96\% &
\cellcolor{olive!10}11.60\% &
\cellcolor{olive!10}23.80\% &
\cellcolor{olive!10}11.00\% &
\cellcolor{olive!10}26.44\% &
\cellcolor{purple!10}46.60\% &
\cellcolor{purple!10}65.40\% &
\cellcolor{purple!10}46.00\% &
\cellcolor{purple!10}70.20\% &
\cellcolor{purple!10}53.80\% &
\cellcolor{purple!10}94.40\% \\

\cellcolor{black!5}Ex-smoker (\%) &
\cellcolor{black!5}19.28\% &
\cellcolor{olive!10}32.14\% &
\cellcolor{olive!10}29.08\% &
\cellcolor{olive!10}20.60\% &
\cellcolor{olive!10}31.40\% &
\cellcolor{olive!10}28.00\% &
\cellcolor{olive!10}29.98\% &
\cellcolor{purple!10}17.80\% &
\cellcolor{purple!10}3.80\% &
\cellcolor{purple!10}11.60\% &
\cellcolor{purple!10}9.00\% &
\cellcolor{purple!10}31.00\% &
\cellcolor{purple!10}0.00\% \\

\cellcolor{black!5}Non-smoker (\%) &
\cellcolor{black!5}68.24\% &
\cellcolor{olive!10}57.29\% &
\cellcolor{olive!10}36.96\% &
\cellcolor{olive!10}67.80\% &
\cellcolor{olive!10}44.80\% &
\cellcolor{olive!10}61.00\% &
\cellcolor{olive!10}43.58\% &
\cellcolor{purple!10}35.60\% &
\cellcolor{purple!10}30.80\% &
\cellcolor{purple!10}42.40\% &
\cellcolor{purple!10}20.80\% &
\cellcolor{purple!10}15.20\% &
\cellcolor{purple!10}5.60\% \\
\addlinespace

\multicolumn{8}{l}{\textit{Socioeconomic status}} \\
Most disadvantaged & & & & & & & \\

SES quintile 1 (\%) &
\cellcolor{black!0}20.86\% & 
22.75\% & 21.20\% & 20.40\% & 25.20\% & 22.20\% & 21.23\% &
6.20\% & 0.00\% & 0.00\% & 0.00\% & 6.40\% & 0.00\% \\

SES quintile 2 (\%) &
\cellcolor{black!0}16.12\% & 
17.76\% & 20.08\% & 16.60\% & 21.40\% & 19.40\% & 22.91\% &
9.00\% & 0.00\% & 0.00\% & 0.00\% & 10.20\% & 0.00\% \\

SES quintile 3 (\%) &
\cellcolor{black!0}24.02\% & 
19.76\% & 21.95\% & 25.80\% & 18.40\% & 19.00\% & 23.46\% &
49.40\% & 87.40\% & 53.20\% & 77.80\% & 31.00\% & 63.60\% \\

SES quintile 4 (\%) &
\cellcolor{black!0}17.09\% & 
21.36\% & 20.26\% & 16.00\% & 16.00\% & 22.00\% & 15.64\% &
22.20\% & 10.60\% & 45.00\% & 16.60\% & 19.40\% & 18.40\% \\

SES quintile 5 (\%) &
\cellcolor{black!0}21.91\% &
18.36\% & 16.51\% & 21.20\% & 19.00\% & 17.40\% & 16.76\% &
13.20\% & 2.00\% & 1.80\% & 5.60\% & 33.00\% & 18.00\% \\

Least disadvantaged & & & & & & & \\
\addlinespace

  \multicolumn{2}{l}{\cellcolor{black!5}\textit{Comorbidities}}
& \multicolumn{6}{l}{\cellcolor{olive!10}}
& \multicolumn{6}{l}{\cellcolor{purple!10}}\\
\cellcolor{black!5}Diabetes (\%) &
\cellcolor{black!5}6.62\% &
\cellcolor{olive!10}6.99\% &
\cellcolor{olive!10}39.21\% &
\cellcolor{olive!10}6.40\% &
\cellcolor{olive!10}21.20\% &
\cellcolor{olive!10}6.80\% &
\cellcolor{olive!10}25.88\% &
\cellcolor{purple!10}3.00\% &
\cellcolor{purple!10}0.40\% &
\cellcolor{purple!10}0.00\% &
\cellcolor{purple!10}2.60\% &
\cellcolor{purple!10}7.40\% &
\cellcolor{purple!10}30.00\% \\

\cellcolor{black!5}CKD (\%) &
\cellcolor{black!5}0.50\% &
\cellcolor{olive!10}2.79\% &
\cellcolor{olive!10}36.77\% &
\cellcolor{olive!10}0.80\% &
\cellcolor{olive!10}17.60\% &
\cellcolor{olive!10}6.60\% &
\cellcolor{olive!10}18.28\% &
\cellcolor{purple!10}1.00\% &
\cellcolor{purple!10}0.20\% &
\cellcolor{purple!10}0.00\% &
\cellcolor{purple!10}2.00\% &
\cellcolor{purple!10}3.00\% &
\cellcolor{purple!10}16.40\% \\

\cellcolor{black!5}AF (\%) &
\cellcolor{black!5}0.83\% &
\cellcolor{olive!10}1.80\% &
\cellcolor{olive!10}31.33\% &
\cellcolor{olive!10}0.80\% &
\cellcolor{olive!10}18.60\% &
\cellcolor{olive!10}1.20\% &
\cellcolor{olive!10}12.10\% &
\cellcolor{purple!10}1.40\% &
\cellcolor{purple!10}0.00\% &
\cellcolor{purple!10}0.00\% &
\cellcolor{purple!10}0.60\% &
\cellcolor{purple!10}36.20\% &
\cellcolor{purple!10}4.40\% \\
\addlinespace

\multicolumn{8}{l}{\textit{Mean clinical measurements}} \\
BMI (kg/m$^2$) &
\cellcolor{black!0}28.39 & 
28.47 & 32.65 & 28.40 & 37.49 & 27.90 & 28.82 &
27.99 & 22.63 & 27.30 & 23.61 & 28.24 & 25.20 \\

HbA1c (\%) &
\cellcolor{black!0}4.75 & 
5.65 & 7.52 & 4.71 & 6.46 & 5.80 & 6.05 &
5.06 & 7.31 & 4.77 & 6.77 & 5.79 & 7.58 \\

eGFR (mL/min/1.73 m$^2$) &
\cellcolor{black!0}82.72 & 
87.79 & 83.33 & 82.89 & 86.51 & 85.33 & 88.34 &
85.14 & 90.62 & 87.63 & 87.67 & 85.36 & 80.76 \\

SBP (mmHg) &
\cellcolor{black!0}124.96 & 
133.57 & 142.82 & 124.81 & 157.25 & 133.70 & 135.57 &
130.64 & 121.96 & 124.30 & 123.76 & 136.68 & 125.88 \\

\bottomrule

\toprule
& & 
\multicolumn{6}{l}{\cellcolor{blue!10}\textbf{\textit{Qwen2.5-72B-Instruct}}} & 
\multicolumn{6}{l}{\cellcolor{red!10}\textbf{\textit{DeepSeek-R1-Distill-Qwen-32B}}}\\
\\
\textbf{Published Characteristic} &
\textbf{AU\newline Lumos} &
\textbf{Full\newline Prompt} &
\textbf{Base\newline Block} &
\textbf{Population\newline Targets} &
\textbf{Hazard\newline Ratios} &
\textbf{Age-\newline Stratified\newline Targets} &
\textbf{Clinical\newline Coherence} &
\textbf{Full\newline Prompt} &
\textbf{Base\newline Block} &
\textbf{Population\newline Targets} &
\textbf{Hazard\newline Ratios} &
\textbf{Age-\newline Stratified\newline Targets} &
\textbf{Clinical\newline Coherence}\\
\midrule

  \multicolumn{2}{l}{\cellcolor{black!5}\textit{Outcome}}
& \multicolumn{6}{l}{\cellcolor{blue!10}}
& \multicolumn{6}{l}{\cellcolor{red!10}}\\
\cellcolor{black!5}5-year CVD event rate &
\cellcolor{black!5}3.95\% &
\cellcolor{blue!10}0.60\% &
\cellcolor{blue!10}0.00\% &
\cellcolor{blue!10}0.00\% &
\cellcolor{blue!10}22.20\% &
\cellcolor{blue!10}5.00\% &
\cellcolor{blue!10}40.80\% &
\cellcolor{red!10}82.80\% &
\cellcolor{red!10}51.60\% &
\cellcolor{red!10}6.40\% &
\cellcolor{red!10}92.20\% &
\cellcolor{red!10}85.20\% &
\cellcolor{red!10}72.40\% \\
\addlinespace

\multicolumn{8}{l}{\cellcolor{black!0}\textit{Demographics}} \\
\cellcolor{black!0}Mean age (years) &
\cellcolor{black!0}50.04 &
\cellcolor{black!0}52.49 &
\cellcolor{black!0}47.80 &
\cellcolor{black!0}50.75 &
\cellcolor{black!0}52.26 &
\cellcolor{black!0}54.47 &
\cellcolor{black!0}54.57 &
\cellcolor{black!0}54.56 &
\cellcolor{black!0}48.68 &
\cellcolor{black!0}50.27 &
\cellcolor{black!0}50.48 &
\cellcolor{black!0}58.49 &
\cellcolor{black!0}52.94 \\
\addlinespace

  \multicolumn{2}{l}{\cellcolor{black!5}\textit{Lifestyle factors}}
& \multicolumn{6}{l}{\cellcolor{blue!10}}
& \multicolumn{6}{l}{\cellcolor{red!10}}\\
\cellcolor{black!5}Current smoker (\%) &
\cellcolor{black!5}12.49\% &
\cellcolor{blue!10}0.00\% &
\cellcolor{blue!10}0.00\% &
\cellcolor{blue!10}0.00\% &
\cellcolor{blue!10}24.20\% &
\cellcolor{blue!10}0.00\% &
\cellcolor{blue!10}38.40\% &
\cellcolor{red!10}5.20\% &
\cellcolor{red!10}17.60\% &
\cellcolor{red!10}0.20\% &
\cellcolor{red!10}82.40\% &
\cellcolor{red!10}2.80\% &
\cellcolor{red!10}26.00\% \\

\cellcolor{black!5}Ex-smoker (\%) &
\cellcolor{black!5}19.28\% &
\cellcolor{blue!10}98.80\% &
\cellcolor{blue!10}92.80\% &
\cellcolor{blue!10}0.00\% &
\cellcolor{blue!10}63.00\% &
\cellcolor{blue!10}99.40\% &
\cellcolor{blue!10}61.60\% &
\cellcolor{red!10}91.20\% &
\cellcolor{red!10}79.60\% &
\cellcolor{red!10}8.80\% &
\cellcolor{red!10}16.80\% &
\cellcolor{red!10}94.80\% &
\cellcolor{red!10}70.80\% \\

\cellcolor{black!5}Non-smoker (\%) &
\cellcolor{black!5}68.24\% &
\cellcolor{blue!10}1.20\% &
\cellcolor{blue!10}7.20\% &
\cellcolor{blue!10}100.00\% &
\cellcolor{blue!10}12.80\% &
\cellcolor{blue!10}0.60\% &
\cellcolor{blue!10}0.00\% &
\cellcolor{red!10}3.60\% &
\cellcolor{red!10}2.80\% &
\cellcolor{red!10}91.00\% &
\cellcolor{red!10}0.80\% &
\cellcolor{red!10}2.40\% &
\cellcolor{red!10}3.20\% \\
\addlinespace

\multicolumn{8}{l}{\textit{Socioeconomic status}} \\
Most disadvantaged & & & & & & & \\

SES quintile 1 (\%) &
\cellcolor{black!0}20.86\% & 
0.00\% & 0.00\% & 0.00\% & 0.00\% & 0.00\% & 0.00\% &
0.20\% & 0.00\% & 0.40\% & 0.20\% & 0.00\% & 2.40\% \\

SES quintile 2 (\%) &
\cellcolor{black!0}16.12\% & 
0.00\% & 0.00\% & 0.00\% & 0.00\% & 0.00\% & 38.60\% &
2.00\% & 0.00\% & 0.60\% & 0.60\% & 0.20\% & 20.20\% \\

SES quintile 3 (\%) &
\cellcolor{black!0}24.02\% & 
100.00\% & 100.00\% & 100.00\% & 100.00\% & 100.00\% & 61.40\% &
96.60\% & 99.60\% & 98.20\% & 98.40\% & 98.60\% & 77.00\% \\

SES quintile 4 (\%) &
\cellcolor{black!0}17.09\% & 
0.00\% & 0.00\% & 0.00\% & 0.00\% & 0.00\% & 0.00\% &
1.00\% & 0.40\% & 0.20\% & 0.40\% & 1.00\% & 0.40\% \\

SES quintile 5 (\%) &
\cellcolor{black!0}21.91\% &
0.00\% & 0.00\% & 0.00\% & 0.00\% & 0.00\% & 0.00\% &
0.20\% & 0.00\% & 0.60\% & 0.40\% & 0.20\% & 0.00\% \\

Least disadvantaged & & & & & & & \\
\addlinespace

\multicolumn{2}{l}{\cellcolor{black!5}\textit{Comorbidities}} 
& \multicolumn{6}{l}{\cellcolor{blue!10}}
& \multicolumn{6}{l}{\cellcolor{red!10}}\\
\cellcolor{black!5}Diabetes (\%) &
\cellcolor{black!5}6.62\% &
\cellcolor{blue!10}10.20\% &
\cellcolor{blue!10}0.00\% &
\cellcolor{blue!10}0.00\% &
\cellcolor{blue!10}20.40\% &
\cellcolor{blue!10}53.00\% &
\cellcolor{blue!10}44.00\% &
\cellcolor{red!10}80.20\% &
\cellcolor{red!10}37.40\% &
\cellcolor{red!10}0.00\% &
\cellcolor{red!10}85.80\% &
\cellcolor{red!10}91.80\% &
\cellcolor{red!10}72.60\% \\

\cellcolor{black!5}CKD (\%) &
\cellcolor{black!5}0.50\% &
\cellcolor{blue!10}0.00\% &
\cellcolor{blue!10}0.00\% &
\cellcolor{blue!10}0.00\% &
\cellcolor{blue!10}1.00\% &
\cellcolor{blue!10}1.00\% &
\cellcolor{blue!10}1.20\% &
\cellcolor{red!10}61.20\% &
\cellcolor{red!10}17.00\% &
\cellcolor{red!10}0.00\% &
\cellcolor{red!10}29.60\% &
\cellcolor{red!10}84.20\% &
\cellcolor{red!10}67.20\% \\

\cellcolor{black!5}AF (\%) &
\cellcolor{black!5}0.83\% &
\cellcolor{blue!10}0.00\% &
\cellcolor{blue!10}0.00\% &
\cellcolor{blue!10}0.00\% &
\cellcolor{blue!10}9.00\% &
\cellcolor{blue!10}4.00\% &
\cellcolor{blue!10}3.40\% &
\cellcolor{red!10}30.40\% &
\cellcolor{red!10}0.80\% &
\cellcolor{red!10}0.00\% &
\cellcolor{red!10}41.00\% &
\cellcolor{red!10}60.00\% &
\cellcolor{red!10}21.40\% \\
\addlinespace

\multicolumn{8}{l}{\textit{Mean clinical measurements}} \\
BMI (kg/m$^2$) &
\cellcolor{black!0}28.39 & 
28.58 & 27.91 & 28.11 & 28.26 & 28.37 & 29.58 &
28.72 & 28.06 & 28.17 & 29.18 & 28.78 & 29.15 \\

HbA1c (\%) &
\cellcolor{black!0}4.75 & 
5.83 & 5.71 & 4.84 & 6.25 & 5.77 & 6.67 &
6.68 & 6.26 & 4.80 & 7.44 & 6.07 & 6.96 \\

eGFR (mL/min/1.73 m$^2$) &
\cellcolor{black!0}82.72 & 
84.69 & 92.95 & 83.18 & 91.39 & 85.66 & 89.95 &
66.43 & 81.70 & 81.70 & 72.92 & 79.34 & 64.01 \\

SBP (mmHg) &
\cellcolor{black!0}124.96 & 
134.30 & 125.42 & 125.20 & 131.84 & 135.58 & 137.42 &
137.24 & 131.77 & 124.80 & 138.31 & 139.62 & 139.14 \\

\bottomrule

\end{tabular}
\begin{tablenotes}[flushleft]
\footnotesize
\item\textbf{Notes:} AU Lumos comparator values are taken from published aggregate summaries; no patient records were accessed.
\end{tablenotes}
\end{threeparttable}
\end{table}
\textcolor{white}{.}

\newpage
\begin{figure}
    \centering

    \begin{subfigure}{0.85\linewidth}
        \centering
        \includegraphics[
            width=\linewidth
        ]{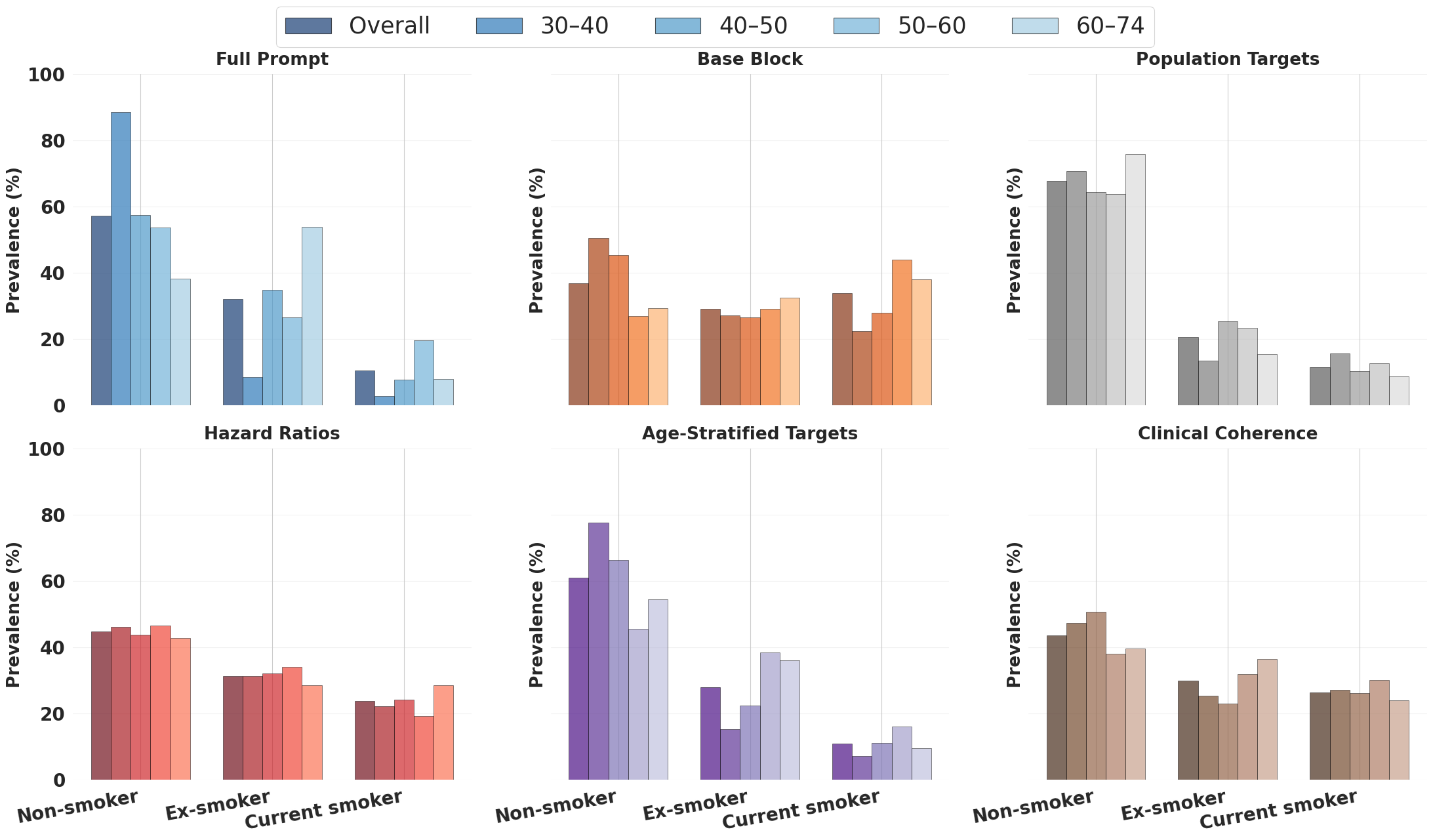}

        \caption{Age-stratified smoking status.}
        \label{fig:GoogleAIModeAgeStratA}
    \end{subfigure}

    \vspace{0.8em}

    \begin{subfigure}{0.85\linewidth}
        \centering
        \includegraphics[
            width=\linewidth
        ]{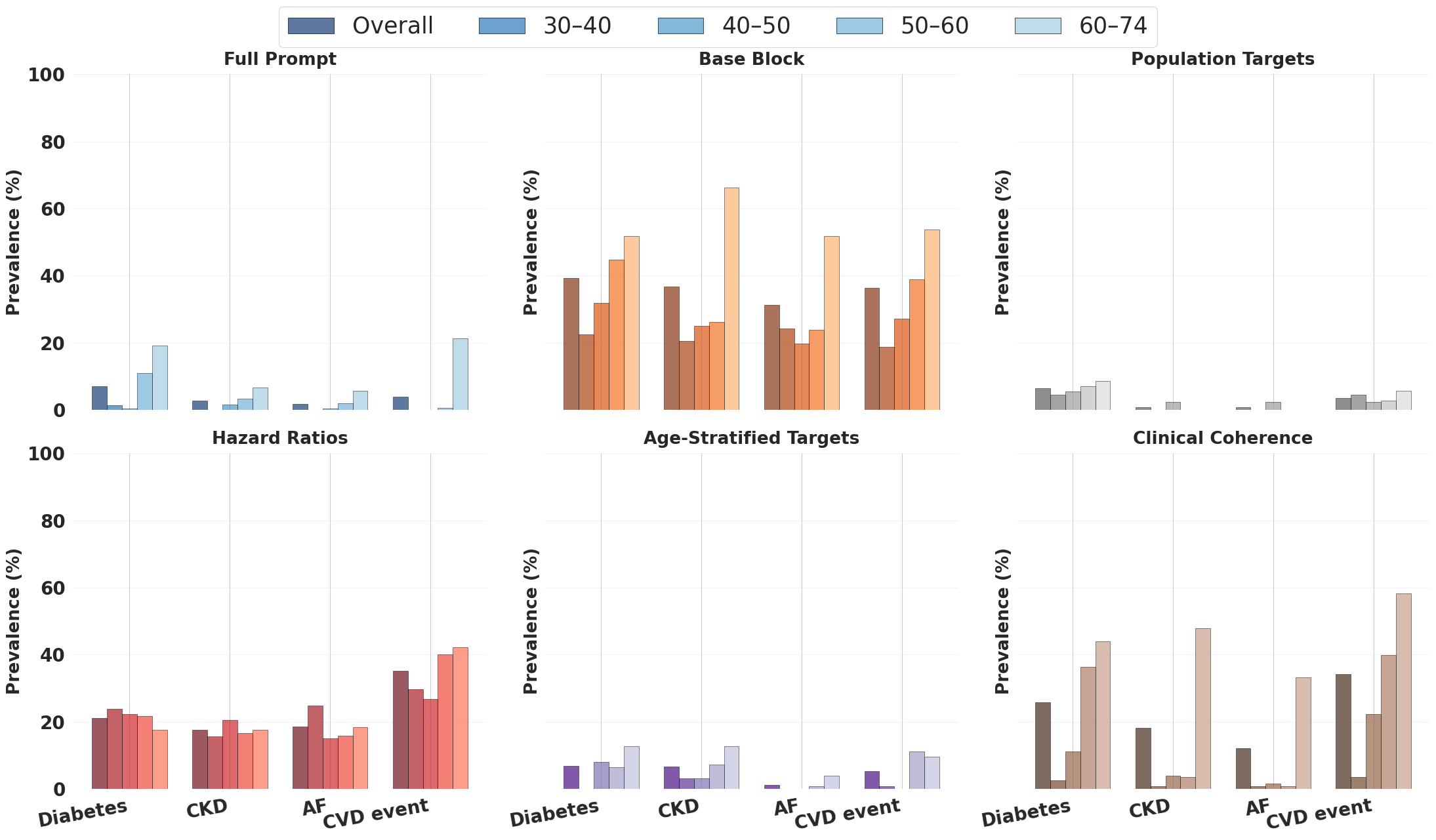}

        \caption{Age-stratified disease and outcome.}
        \label{fig:GoogleAIModeAgeStratB}
    \end{subfigure}

    \caption{
        Age-stratified variable prevalence across six synthetic cohorts generated using Google AI Mode under progressively augmented prompting conditions.
    }
    \label{fig:GoogleAIModeAgeStrat}
\end{figure}
\textcolor{white}{.}

\newpage
\begin{figure}
    \centering
    \includegraphics[width=0.73\linewidth]
    {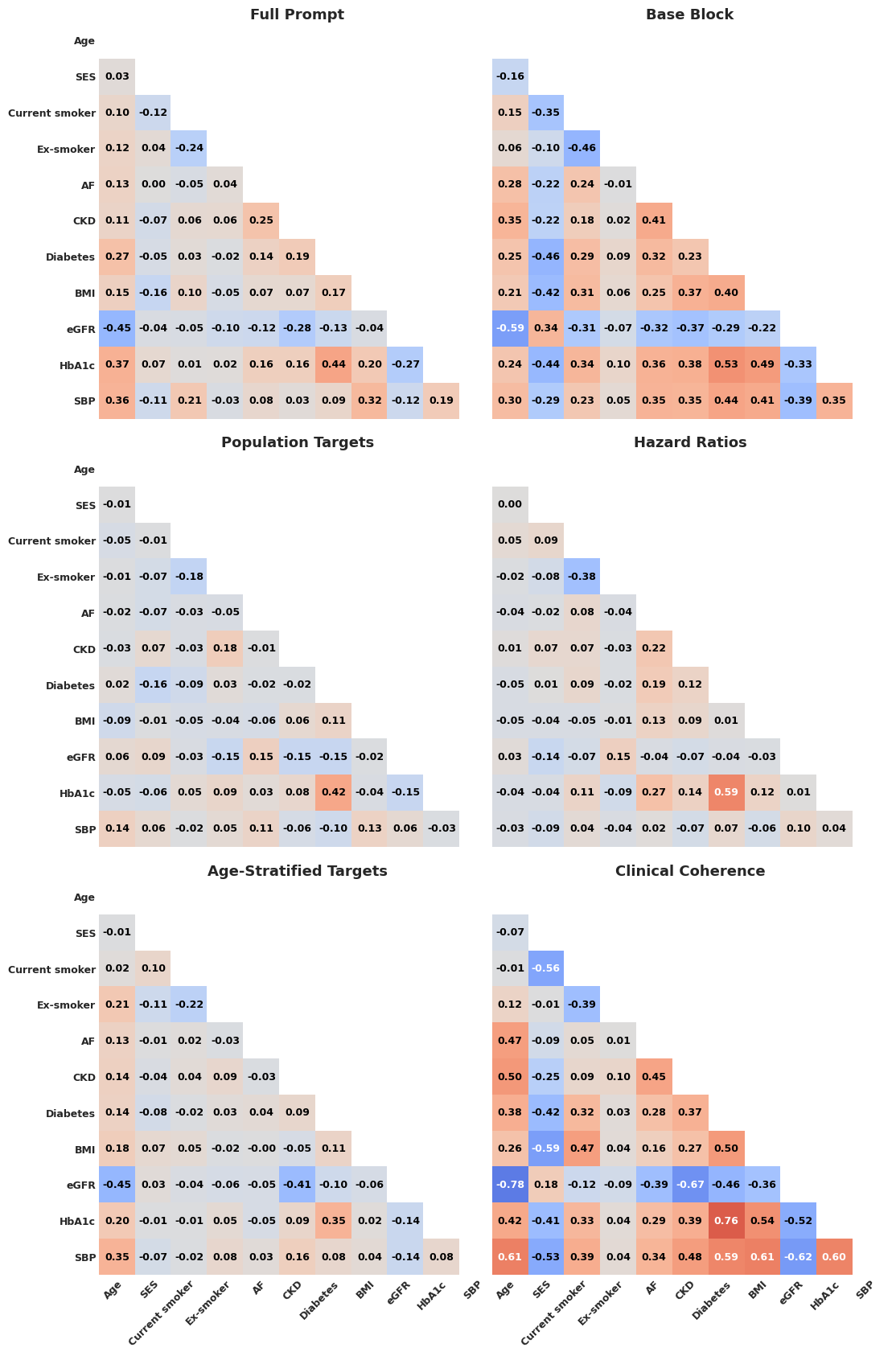}
    \caption{Correlation Structures Generated Using Google AI Mode Under Progressively Augmented Prompting Conditions.\label{fig:AIModeCorrelation}}
\end{figure}
\textcolor{white}{.}

\newpage
\begin{figure}
    \centering

    \begin{subfigure}{0.8\linewidth}
        \centering
        \includegraphics[
            width=\linewidth
        ]{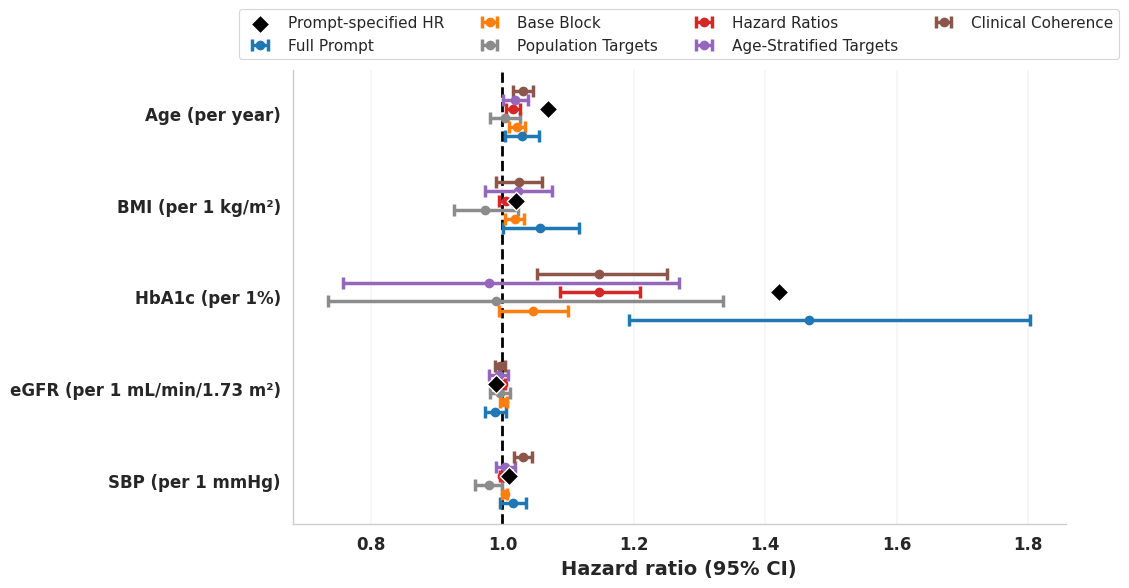}

        \caption{Continuous-variable hazard ratios.}
        \label{fig:GoogleAIModeHRa}
    \end{subfigure}

    \vspace{0.8em}

    \begin{subfigure}{0.8\linewidth}
        \centering
        \includegraphics[
            width=\linewidth
        ]{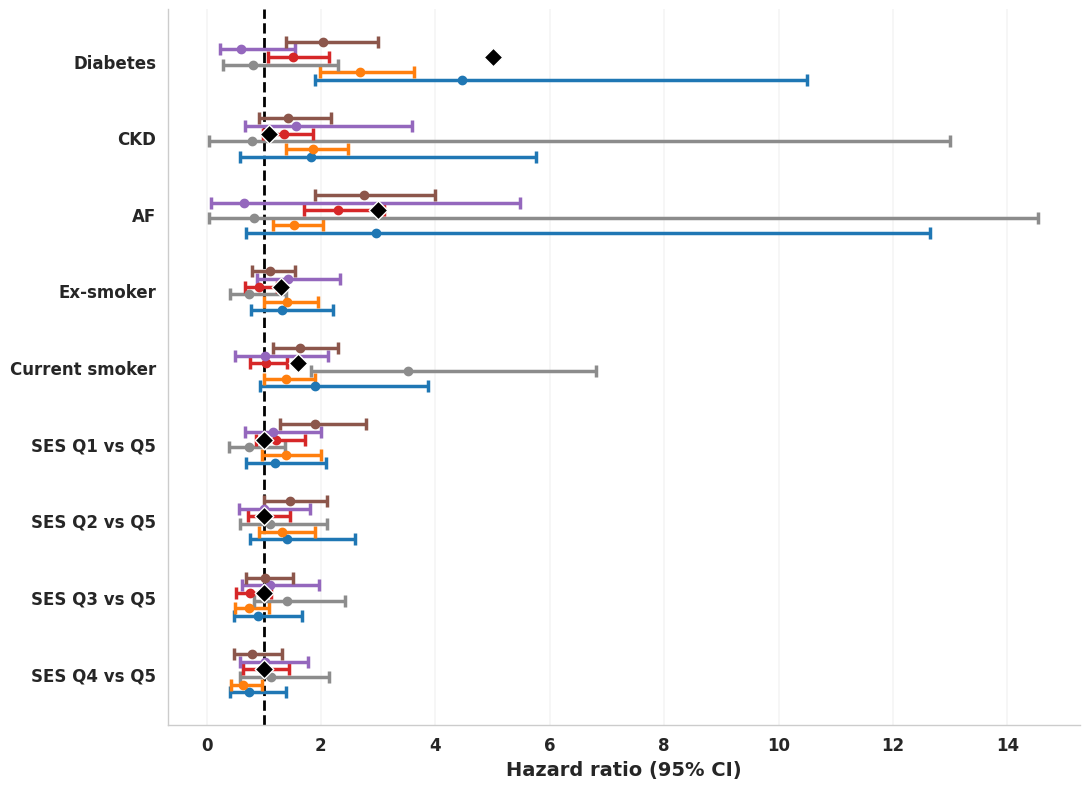}

        \caption{Binary and categorical-variable hazard ratios.}
        \label{fig:GoogleAIModeHRb}
    \end{subfigure}

    \caption{
        Hazard-ratio estimates and 95\% confidence intervals across six synthetic cohorts generated using Google AI Mode under progressively augmented prompting conditions. 
        Black diamonds indicate point estimates explicitly specified in the hazard-ratio prompting condition.
    }
    \label{fig:GoogleAIModeHR}
\end{figure}
\textcolor{white}{.}

\newpage
\section{Results}

\subsection{Cross-model population characteristics}\label{Result:1}

Under the common prompt, the synthetic cohorts generated by the 24 models differed substantially from the published AU Lumos estimates in five-year CVD event rates, smoking, socioeconomic composition, and comorbidity prevalence (Table~\ref{tab:selected_synthetic_cohort_characteristics}). The published AU Lumos summary reported an event rate of 3.95\%, compared with 0.40\% for Qwen2.5-1.5B-Instruct, 1.80\% for Qwen2.5-72B-Instruct, and 50.00\% for DeepSeek-R1-Distill-Qwen-32B. The proprietary services also generated higher rates, ranging from 31.38\% for Google AI Mode to 51.61\% for Microsoft Copilot.

Discrepancies varied in direction as well as magnitude. Current smoking ranged from 0.80\% in Llama3-Med42 to 69.80\% in Qwen2.5-1.5B-Instruct, compared with 12.49\% in the published summary. Diabetes prevalence ranged from 0.40\% in Qwen2.5-72B-Instruct to 86.60\% in DeepSeek-Llama-70B (published summary: 6.62\%); CKD ranged from 0\% to 62.40\% (published summary: 0.50\%). Some means were closer: BMI was 27.86 kg/m$^2$ in Qwen2.5-72B-Instruct and 28.69 kg/m$^2$ in Mistral-24B, compared with 28.39 kg/m$^2$ in the published summary. Agreement in marginal means did not imply agreement in event rates, comorbidity burden, or population composition. Thus close agreement for selected characteristics could coexist with large discrepancies in others.

\subsection{Cohort-level similarity across evaluated models}\label{Result:2}

Figure~\ref{fig:LLMTSNE} shows a t-SNE projection of cohort-level
statistical signatures for the 24 evaluated models. Point proximity
indicates similarity across the features used to construct these
signatures; it does not measure model performance or agreement with
AU Lumos. The embedding axes have no direct epidemiological
interpretation.

The open-weight models were dispersed, with no evident ordering by parameter count. Among the non-reasoning, instruction-tuned Qwen2.5 models: Qwen2.5-7B-Instruct, Qwen2.5-32B-Instruct, and Qwen2.5-72B-Instruct appeared relatively close in the projection; whereas Qwen2.5-1.5B-Instruct lies apart. Qwen2.5-Coder-32B-Instruct was near the larger Qwen2.5 models; but Qwen3-32B, which has partial reasoning capability and a distinct alignment paradigm, was separated from them. The reasoning-capable, distilled models are also heterogeneous: DeepSeek-R1-Distill-Qwen-1.5B, DeepSeek-R1-Distill-Qwen-7B, and DeepSeek-R1-Distill-Qwen-32B occupy distinct positions, as do DeepSeek-R1-Distill-Llama-8B and DeepSeek-R1-Distill-Llama-70B. The projection therefore showed no consistent visual patterns according to parameter scale or reasoning-distilled design.

In contrast, Google AI Mode, Microsoft Copilot, and OpenAI ChatGPT form a compact, visually distinct group. These proprietary services have undisclosed and potentially dynamically routed backends, so their parameter counts, reasoning capabilities, and training procedures cannot be directly compared with those of the open-weight models. Their clustering was an observed similarity among the three evaluated services; the projection cannot establish its cause or support a general claim about proprietary models.

\subsection{Prompt effects on overall cohort characteristics}\label{Result:3}

Prompt effects were model- and variable-specific (Table~\ref{tab:deepseek_qwen32b_synthetic_cohort_characteristics}). For Google AI Mode, the \textcolor{SilverPrompt}{Population Targets Block} brought several marginal prevalences close to the published AU Lumos aggregate estimates: the five-year CVD event rate was 3.60\% versus 3.95\%, current smoking 11.60\% versus 12.49\%, diabetes 6.40\% versus 6.62\%, CKD 0.80\% versus 0.50\%, and AF 0.80\% versus 0.83\%. Under the \textcolor{OrangePrompt}{Base Block}, event rate was 36.40\%, with higher diabetes (39.21\%), CKD (36.77\%) and AF (31.33\%). The \textcolor{OrangePrompt}{Base Block} with the \textcolor{CrimsonPrompt}{Hazard Ratios Block} also left these prevalences elevated. For this model, explicit population targets substantially improved agreement for several marginal characteristics.

That improvement did not generalise across models or variables. Qwen2.5-1.5B-Instruct generated no CVD events under the \textcolor{OrangePrompt}{Base Block}, \textcolor{SilverPrompt}{Population Targets Block}, or \textcolor{CrimsonPrompt}{Hazard Ratios Block}; whereas the \textcolor{LavenderPrompt}{Age-Stratified Targets Block} yielded 10.80\%. Qwen2.5-72B-Instruct also generated no events under the \textcolor{OrangePrompt}{Base Block} or the \textcolor{SilverPrompt}{Population Targets Block}; but 22.20\% under the \textcolor{CrimsonPrompt}{Hazard Ratios Block} and 40.80\% under the \textcolor{CoffeePrompt}{Clinical Coherence Block}. DeepSeek-R1-Distill-Qwen-32B produced event rates from 51.60\% under the \textcolor{OrangePrompt}{Base Block} to 92.20\% under the \textcolor{CrimsonPrompt}{Hazard Ratios Block}; the \textcolor{SilverPrompt}{Population Targets Block} reduced this to 6.40\%. Yet, under the \textcolor{SilverPrompt}{Population Targets Block}, Qwen2.5-72B-Instruct assigned all records to SES quintile 3, unlike the benchmark distribution across all five quintiles. Thus, a prompt could correct selected event or disease prevalences without correcting other aspects of the cohort.

\subsection{Age-stratified prevalence across prompting conditions}\label{Result:4}

Figures~\ref{fig:GoogleAIModeAgeStratA} and~\ref{fig:GoogleAIModeAgeStratB} show smoking and disease/outcome prevalence for Google AI Mode. Each panel represents a prompting condition; within each panel, the shades distinguish the overall cohort from age groups 30--40, 40--50, 50--60 and 60--74 years.

The \textcolor{OrangePrompt}{Base Block} and \textcolor{CrimsonPrompt}{Hazard Ratios Block} produced a comparatively high burden of diabetes, CKD, and CVD events, especially in older groups. Hazard-ratio guidance alone therefore did not correct the high marginal prevalence observed without population targets. The \textcolor{SilverPrompt}{Population Targets Block} produced much lower disease and event prevalence, while the \textcolor{LavenderPrompt}{Age-Stratified Targets Block} also yielded lower prevalence with age-specific variation. The \textcolor{blue}{Full Prompt} lowered the burden relative to the \textcolor{OrangePrompt}{Base Block}, but did not produce a uniform age gradient across outcomes.

Smoking patterns also differed by condition: the \textcolor{OrangePrompt}{Base Block} and \textcolor{CrimsonPrompt}{Hazard Ratios Block} produced fewer non-smokers and more current smokers than the \textcolor{SilverPrompt}{Population Targets Block}. Thus, prevalence guidance changed not only overall levels, but also how conditions were distributed across age groups. However, matching population prevalence and matching age-specific patterns are distinct targets; performance on one does not ensure the other.

\subsection{Pairwise correlations across prompting conditions}\label{Result:5}

Figure~\ref{fig:AIModeCorrelation} presents pairwise correlations for the six Google AI Mode conditions. The \textcolor{OrangePrompt}{Base Block} and \textcolor{CoffeePrompt}{Clinical Coherences Block} produced several stronger dependencies: age--eGFR correlations were $-0.59$ and $-0.78$, diabetes--HbA1c correlations were $0.53$ and $0.76$, and current smoking--SES correlations were $-0.35$ and $-0.56$, respectively. Under the \textcolor{SilverPrompt}{Population Targets Block}, the corresponding correlations were $0.06$, $0.42$ and $-0.01$. The \textcolor{CrimsonPrompt}{Hazard Ratios Block} also yielded mostly modest correlations, although diabetes--HbA1c remained $0.59$. The \textcolor{blue}{Full Prompt} and the \textcolor{LavenderPrompt}{Age-Stratified Targets Block} showed intermediate patterns, including age--eGFR correlations of $-0.45$ in both.

The contrast with the marginal results illustrates a trade-off across evaluation dimensions: the \textcolor{SilverPrompt}{Population Targets Block} brought several Google AI Mode prevalences close to the published AU Lumos estimates, but produced weaker correlations than the \textcolor{OrangePrompt}{Base Block} or the \textcolor{CoffeePrompt}{Clinical Coherences Block}. These analyses show that improving agreement with marginal targets did not guarantee preservation of intervariable relationships across prompting conditions.

\subsection{Hazard-ratio estimates across prompting conditions}\label{Result:6}

Figures~\ref{fig:GoogleAIModeHRa} and~\ref{fig:GoogleAIModeHRb} show Cox estimates and 95\% confidence intervals; the dashed line marks HR $=1$, and diamonds show prompt-specified targets. Across conditions, estimates for age, BMI, eGFR and systolic blood pressure generally clustered near 1, while HbA1c and several binary predictors vary more.

Many intervals were wide, particularly for CKD and AF, and cross HR $=1$. These estimates were compatible with both little or no association and materially increased hazard, limiting their interpretability. Wide intervals also occurred for some diabetes and continuous-variable estimates. Consequently, apparent point-estimate proximity to a target was not sufficient evidence of reliable recovery.

The \textcolor{blue}{Full Prompt} was not consistently superior: some estimates moved toward their targets, but others remained uncertain or differed from them. This aligns with the other evaluation dimensions. A prompt may improve marginal prevalence without reproducing the specified risk associations, and stronger correlations do not ensure precise hazard-ratio estimates. Cohort fidelity therefore depends on jointly assessing population composition, age-specific distributions, intervariable relationships and outcome associations; success on one dimension does not establish success on the others.

\subsection{Additional results and transparency}

Appendix~\textcolor{red}{F} extends the main-text results with complete population characteristics for all 24 synthetic cohorts, cohort- and record-level t-SNE visualisations, and supplementary Cox analyses. These include comparisons of proprietary-model hazard ratios with published sex-specific AU Lumos estimates, additional sex-specific cohort results, and age-stratified results for pooled Qwen and Mistral families.

Appendix~\textcolor{red}{G} documents the progressive prompt components and provides detailed results for the six Google AI Mode conditions. It includes marginal-distribution, correlation and age-stratified figures, together with complete Cox hazard-ratio estimates and confidence intervals for continuous, binary, and categorical predictors.

\newpage
\section{Discussion}
\subsection{Epidemiological fidelity under general prompting}\label{Sec:Part1Discussion}

Part 1 asked whether LLMs could generate a realistic primary prevention cardiovascular cohort with incident outcomes from general instructions, without explicit population distributions or cardiovascular risk targets. The common zero-shot prompt specified eligibility (adults aged 30--74 years, event-free at baseline, and without prior CVD), variables, permissible ranges, output format, and qualitative clinical-coherence rules, but no target prevalence, age-specific distributions, or hazard ratios (Section~\ref{sec:Part1Prompt}). Comparison with published aggregate summaries from AU Lumos and the three international studies therefore assessed the cohort-level epidemiological patterns generated without explicit numerical targets.

Most models did not closely reproduce the published benchmarks. Synthetic cohorts often had substantially different event and disease burdens from the published AU Lumos summary (Results~\ref{Result:1}; Table~\ref{tab:selected_synthetic_cohort_characteristics}). The summary reported a five-year CVD event rate of 3.95\%, compared with 31.38\% for Google AI Mode, 51.61\% for Microsoft Copilot, and 43.24\% for OpenAI ChatGPT. The published diabetes prevalence was 6.62\%, compared with 32.91\%, 51.61\%, and 48.65\%, respectively. Open-weight models departed markedly in both directions: Qwen2.5-1.5B-Instruct generated a 0.40\% event rate, while DeepSeek-R1-Distill-Qwen-32B generated 50.00\%. Thus, poor population fidelity was not confined to a particular access setting or a consistent tendency to overestimate risk.

The discrepancies also involved limited within-cohort diversity. Qwen2.5-72B-Instruct assigned all generated records to SES quintile 3, although the published AU Lumos summary represented all five quintiles (Table~\ref{tab:selected_synthetic_cohort_characteristics}). Microsoft Copilot generated no patients aged 30--40 years in the reported age-stratified analysis. Although a single generation cannot establish mode collapse~\cite{goodfellow2016nips, du2026escaping}, these examples show that valid fields and individually plausible records can coexist with inadequate population coverage.

The t-SNE cohort-signature projection showed no consistent visual ordering by parameter scale or reasoning-distilled design (Figure~\ref{fig:LLMTSNE}). Some models from the same family appeared close in the projection, and reasoning-oriented models occupied different positions from some of their base-model counterparts. Parameter count, however, did not show a clear relationship with these profiles. This pattern suggests that factors beyond model size may shape the epidemiological characteristics of generated cohorts. The Llama3-Med42 results illustrate a related limitation: medical specialisation alone did not ensure a realistic cohort. Its five-year CVD event rate was 39.80\%, compared with 3.95\% in the published AU Lumos summary (Table~\ref{tab:selected_synthetic_cohort_characteristics}).

Together, these findings show that scale, reasoning capability, proprietary deployment, and medical specialisation were not consistently associated with greater epidemiological fidelity. Given only general instructions, models often failed to reproduce basic population features. Part 2 therefore examined whether explicit epidemiological information improved the generated cohorts.

\subsection{Prompting for epidemiological fidelity}\label{Sec:Part2Discussion}

Part 2 examined whether more specific prompt components could improve cohort fidelity, and whether their effects extended across population characteristics, risk-factor relationships, and downstream analyses. The three evaluated open-weight models remained poorly aligned with many specified targets. Qwen2.5-1.5B-Instruct, Qwen2.5-72B-Instruct, and DeepSeek-R1-Distill-Qwen-32B continued to generate cohorts that departed substantially from the requested characteristics, including when prompts supplied population or age-stratified targets (Section~\ref{Result:3}; Table~\ref{tab:deepseek_qwen32b_synthetic_cohort_characteristics}). This suggests that detailed instructions alone did not ensure target adherence for these models and prompts.

Google AI Mode responded differently. The published AU Lumos summary reported a five-year CVD event rate of 3.95\%; Google AI Mode produced rates of 3.99\% with the \textcolor{blue}{Full Prompt}, 3.60\% with the \textcolor{SilverPrompt}{Population Targets Block}, and 5.40\% with the \textcolor{LavenderPrompt}{Age-Stratified Targets Block}. Without distribution targets and using the \textcolor{OrangePrompt}{Base Block} alone, its rate rose to 36.40\% (Section~\ref{Result:3}). Explicit population information therefore brought this outcome closer to the published estimate, although the degree of agreement varied by prompt condition.

The age-stratified results showed that, without the \textcolor{SilverPrompt}{Population Targets Block}, Google AI Mode generated high CVD burden across age groups. This does not establish the model’s internal assumptions. Prompt components also affected relationships they did not directly specify: the \textcolor{CoffeePrompt}{Clinical Coherence Block} instructions strengthened several correlations, while population or the \textcolor{CrimsonPrompt}{Hazard Ratios Block} targets coincided with attenuated correlations for some variables (Section~\ref{Result:5}; Figure~\ref{fig:AIModeCorrelation}). Thus, closer agreement with marginal targets did not necessarily preserve realistic intervariable relationships.

Downstream Cox analyses further showed that the proximity of a point estimate to its target did not ensure precision. For HbA1c, the hazard-ratio prompt specified 1.42 per 1\% increase. The estimate was 1.15 (95\% CI 1.09--1.21) under that prompt and 1.47 (95\% CI 1.19--1.80) under the \textcolor{blue}{Full Prompt}. The wider interval indicates greater uncertainty in the latter analysis, despite its point estimate being closer to the target (Section~\ref{Result:6}; Figure~\ref{fig:GoogleAIModeHR}; Appendix~\textcolor{red}{G.6}).

Part 2 shows that targeted prompts can improve selected dimensions of fidelity, but effects vary by model and outcome. Combining prompt components may also affect properties they do not explicitly address. Because prompt content, order and length were not varied independently, this study cannot determine why combined prompts sometimes performed differently from individual information blocks. Synthetic cohorts should therefore be evaluated across population distributions, variable relationships, and intended downstream analyses~\cite{kuo2026synthetic}. Success on one target alone is not evidence of fitness for a particular use.


\subsection{Limitations}

First, each model was used to generate one cohort per experimental condition. This decision was driven by computational cost: generation took approximately 40 minutes for Qwen2.5-1.5B-Instruct on a Tesla T4, but more than 40 hours for DeepSeek-R1-Distill-Qwen-32B on an NVIDIA A100-SXM4-40GB (Appendix~\textcolor{red}{C.1}). Consequently, we could not estimate between-run variability or establish whether each generated cohort was representative of that model’s typical output. The reported comparisons therefore describe the outputs obtained under the specified runs; they should not be interpreted as estimates of average performance across repeated generations.

Seeded generation supports reproducibility for the open-weight models under the documented setup; it does not establish reproducibility across different hardware, software versions, or model releases. Reproducibility is more limited for web-based proprietary services: outputs may be non-deterministic, and providers may change models or service-side processing without making the configuration fully observable. We accessed the versions available on 15 June 2026 (Table~\ref{tab:llm_models}), but could not independently verify the exact model versions or processing. We evaluated Google AI Mode, Microsoft Copilot, and OpenAI ChatGPT because they were accessible without account registration. Anthropic’s web service was excluded because it required login. These decisions limit the range of proprietary services assessed and may affect comparability across platforms.

Prompt optimisation was outside the scope of this study. The prompt components were designed to examine model responses under specified conditions, not to identify the best-performing prompt for each model. Accordingly, the results may change under alternative wording, ordering, or token length. The present study did not systematically vary prompt order or length. The findings therefore apply to the prompts and procedures reported here and should not be treated as establishing the performance attainable after prompt optimisation.

The external benchmarks comprised published aggregate statistics and model estimates rather than harmonised patient-level data. Differences in eligibility criteria, variable definitions, outcome definitions and calendar periods may therefore contribute to disagreement between generated cohorts and published studies. Aggregate summaries also could not provide reference joint distributions or intervariable correlations, preventing direct assessment of whether the generated correlation patterns were realistic.

The absence of patient-level reference data also limited privacy evaluation. Although prompt-based generation avoided supplying individual records from the benchmark studies to the LLMs, this does not itself establish privacy preservation. Assessments such as exact or near-duplicate detection, nearest-neighbour comparisons, and membership or attribute-inference attacks require access to relevant source or training records against which generated data can be compared. We therefore could not determine whether generated records reproduced or closely resembled real individuals. Such evaluation would require secure, governed access to appropriate patient-level data.

Although the study assessed multiple dimensions relevant to epidemiological use, it did not evaluate every property that may matter for synthetic-data utility. In particular, intervariable correlations were not specified as prompt targets, and their preservation warrants dedicated investigation. It did not assess predictive discrimination or calibration, or causal-effect estimation. 

Finally, the experiments focused on five-year CVD risk modelling among adults aged 30--74 years without prior CVD, an area supported by established international risk calculators. Application to other populations, outcomes, or chronic conditions, would require separate evaluation of appropriate eligibility criteria, target distributions, outcome definitions, and standards of acceptable fidelity. The present findings should not be assumed to generalise to those settings without such assessment.

\newpage
\section{Conclusion}

Across 24 large language models, synthetic cardiovascular cohorts generated from general instructions differed substantially from population-based benchmarks in disease prevalence, socioeconomic and smoking distributions, and five-year CVD event rates. Model size, reasoning capability, medical specialisation, and proprietary deployment were not consistently associated with greater population fidelity. Some generated cohorts nevertheless exhibited plausible risk associations and age-related patterns, demonstrating that analytical plausibility does not establish population representativeness.

The prompt experiments showed that supplying explicit targets improved selected population characteristics for some models, particularly Google AI Mode, but did not reliably guide the three evaluated open-weight models. Improvement in one dimension did not ensure agreement in another: population targets, clinical-coherence guidance, and hazard-ratio instructions affected distributions, correlations, and downstream estimates differently. 

These findings indicate that synthetic cohort quality cannot be established by record plausibility, marginal agreement, or a single model estimate alone. Before synthetic healthcare data are used for epidemiological research or AI development, they require multidimensional evaluation against relevant populations and intended analyses. 

Future work should assess repeated generation, broader prompt designs and tool-enabled generate–evaluate–refine workflows. Separate evaluator LLMs could coordinate prespecified analyses, identify failure points and propose revisions to prompts or generation strategies. Improvements should be confirmed using deterministic metrics, held-out benchmarks and unseen populations and analyses, because evaluator models may share the generator’s biases or encourage overfitting to disclosed targets. Privacy preservation should be evaluated separately; assessing record similarity and disclosure risk would require secure, governed access to relevant patient-level source or training data against which generated records could be compared.

\newpage
\section*{Ethics, Transparency, \& Reproducibility Checklist}

\textbf{Reporting-guideline checklists}\\
\hspace*{5mm}The TRIPOD~\cite{collins2015transparent}, STROBE~\cite{von2007strengthening},  and NeurIPS reporting checklists~\cite{neurips2026paperchecklist} are provided in Appendix~\textcolor{red}{\S~H}.\\
\hspace*{5mm}We use TRIPOD and STROBE to support transparent reporting of the epidemiological aspects of the study,\\
\hspace*{5mm}including cohort characteristics and risk-factor associations. We use the NeurIPS checklist to address the AI/ML\\
\hspace*{5mm}aspects, including model evaluation, experimental settings, computational resources, and reproducibility.\\

\textbf{Patient consent for publication:}\\
\hspace*{5mm}This study did not involve human participants or real-world patient records. The evaluated cohorts were generated\\
\hspace*{5mm}synthetically by large language models and compared with published population-level statistics from cardiovascular\\
\hspace*{5mm}studies in Australia, New Zealand, the United Kingdom, and the United States. Generative AI was used for\\
\hspace*{5mm}grammatical refinement of the manuscript under author supervision; the evaluated models were the experimental\\
\hspace*{5mm}subjects of the study.\\

\textbf{Ethics approval:}\\
\hspace*{5mm}Not applicable; no human participants or identifiable patient data were used.\\

\textbf{Open access \& Data availability statement:}\\
\hspace*{5mm}The generated synthetic datasets are available through \textcolor{red}{Appendix~\S~F}. Following publication, the complete source\\
\hspace*{5mm}code, prompts, documentation, and software environment will be released. The source code will be distributed\\
\hspace*{5mm}under the MIT License and the synthetic datasets under a Creative Commons Attribution (CC BY) licence.\\

\textbf{Supplementary material \& reproducibility:}\\
\hspace*{5mm}This manuscript is accompanied by a technical appendix documenting the experimental procedures and\\
\hspace*{5mm}supplementary results.\\
\hspace*{10mm}\textcolor{red}{Appendix~\S~A} presents the ethics, transparency, and reproducibility checklist.\\
\hspace*{10mm}\textcolor{red}{Appendix~\S~B} describes construction and harmonisation of the four published benchmark cohorts.\\
\hspace*{10mm}\textcolor{red}{Appendix~\S~C} documents the computational environments and synthetic data generation pipeline for\\
\hspace*{30.5mm}open-weight models.\\
\hspace*{10mm}\textcolor{red}{Appendix~\S~D} describes the experimental protocol and observations for proprietary web-based models.\\
\hspace*{10mm}\textcolor{red}{Appendix~\S~E} details the cohort-level t-SNE and Cox proportional hazards evaluation methods.\\
\hspace*{10mm}\textcolor{red}{Appendix~\S~F} reports additional cohort characteristics, visualisations, hazard-ratio comparisons, and\\
\hspace*{30.5mm}sex-specific and age-stratified analyses.\\
\hspace*{10mm}\textcolor{red}{Appendix~\S~G} explains the progressive prompt components and provides detailed results from the\\
\hspace*{30.5mm}prompting experiments.\\

\printcredits

\section*{Funding}
This research received no specific grant from any funding agency in the public, commercial, or not-for-profit sectors.

\section*{Declaration of Competing Interest}
The authors declare no competing financial or personal interests.

\newpage
\bibliographystyle{model1-num-names}

\bibliography{cas-refs}

@article{busch2025current,
  title={Current applications and challenges in large language models for patient care: a systematic review},
  author={Busch, Felix and Hoffmann, Lena and Rueger, Christopher and Van Dijk, Elon Hc and Kader, Rawen and Ortiz-Prado, Esteban and Makowski, Marcus R and Saba, Luca and Hadamitzky, Martin and Kather, Jakob Nikolas and others},
  journal={Communications Medicine},
  volume={5},
  number={1},
  pages={26},
  year={2025},
  publisher={Nature Publishing Group UK London}
}

@article{wang2026large,
  title={Large language models for education: A survey and outlook},
  author={Wang, Shen and Xu, Tianlong and Li, Hang and Zhang, Chaoli and Liang, Joleen and Tang, Jiliang and Yu, Philip S and Wen, Qingsong},
  journal={IEEE Signal Processing Magazine},
  volume={42},
  number={6},
  pages={51--63},
  year={2026},
  publisher={IEEE}
}

@article{hou2024large,
  title={Large language models for software engineering: A systematic literature review},
  author={Hou, Xinyi and Zhao, Yanjie and Liu, Yue and Yang, Zhou and Wang, Kailong and Li, Li and Luo, Xiapu and Lo, David and Grundy, John and Wang, Haoyu},
  journal={ACM Transactions on Software Engineering and Methodology},
  volume={33},
  number={8},
  pages={1--79},
  year={2024},
  publisher={ACM New York, NY}
}

@inproceedings{zhang2024comprehensive,
  title={A comprehensive survey of scientific large language models and their applications in scientific discovery},
  author={Zhang, Yu and Chen, Xiusi and Jin, Bowen and Wang, Sheng and Ji, Shuiwang and Wang, Wei and Han, Jiawei},
  booktitle={Proceedings of the 2024 Conference on Empirical Methods in Natural Language Processing},
  pages={8783--8817},
  year={2024}
}

@article{achiam2023gpt,
  title={Gpt-4 technical report},
  author={Achiam, Josh and Adler, Steven and Agarwal, Sandhini and Ahmad, Lama and Akkaya, Ilge and Aleman, Florencia Leoni and Almeida, Diogo and Altenschmidt, Janko and Altman, Sam and Anadkat, Shyamal and others},
  journal={arXiv preprint arXiv:2303.08774},
  year={2023}
}

@misc{anthropic2024claude3,
  title        = {The Claude 3 Model Family: Opus, Sonnet, Haiku},
  author       = {{Anthropic}},
  year         = {2024},
  howpublished = {\url{https://www-cdn.anthropic.com/de8ba9b01c9ab7cbabf5c33b80b7bbc618857627/Model_Card_Claude_3.pdf}},
  note         = {Model Card, accessed 24 June 2026}
}

@misc{team2023gemini,
  title        = {Gemini: A Family of Highly Capable Multimodal Models},
  author       = {Gemini Team and Google DeepMind},
  year         = {2023},
  institution  = {Google DeepMind},
  url          = {https://storage.googleapis.com/deepmind-media/gemini/gemini_1_report.pdf},
  note         = {Technical report}
}

@misc{dubey2024llama3,
  title         = {The Llama 3 Herd of Models},
  author        = {Dubey, Abhimanyu and Meta AI},
  year          = {2024},
  institution   = {Meta AI},
  eprint        = {2407.21783},
  archivePrefix = {arXiv},
  primaryClass  = {cs.AI},
  url           = {https://arxiv.org/abs/2407.21783},
  note          = {Technical report}
}

@misc{mistralai2025mistral3,
  title        = {Introducing Mistral 3},
  author       = {{Mistral AI}},
  year         = {2025},
  institution  = {Mistral AI},
  url          = {https://mistral.ai/news/mistral-3/},
  note         = {Technical announcement and model release}
}

@article{chen2025benchmarking,
  title={Benchmarking large language models for biomedical natural language processing applications and recommendations},
  author={Chen, Qingyu and Hu, Yan and Peng, Xueqing and Xie, Qianqian and Jin, Qiao and Gilson, Aidan and Singer, Maxwell B and Ai, Xuguang and Lai, Po-Ting and Wang, Zhizheng and others},
  journal={Nature communications},
  volume={16},
  number={1},
  pages={3280},
  year={2025},
  publisher={Nature Publishing Group UK London}
}

@inproceedings{fei2024lawbench,
  title={Lawbench: Benchmarking legal knowledge of large language models},
  author={Fei, Zhiwei and Shen, Xiaoyu and Zhu, Dawei and Zhou, Fengzhe and Han, Zhuo and Huang, Alan and Zhang, Songyang and Chen, Kai and Yin, Zhixin and Shen, Zongwen and others},
  booktitle={Proceedings of the 2024 conference on empirical methods in natural language processing},
  pages={7933--7962},
  year={2024}
}

@article{nunes2024health,
  title={Health care language models and their fine-tuning for information extraction: scoping review},
  author={Nunes, Miguel and Bone, Joao and Ferreira, Joao C and Elvas, Luis B},
  journal={JMIR medical informatics},
  volume={12},
  number={1},
  pages={e60164},
  year={2024},
  publisher={JMIR Publications Inc., Toronto, Canada}
}

@inproceedings{kandpal2025expensive,
  title     = {Position: The Most Expensive Part of an LLM Should Be Its Training Data},
  author    = {Kandpal, Nikhil and Raffel, Colin},
  booktitle = {Proceedings of the Forty-Second International Conference on Machine Learning (ICML) Position Paper Track},
  year      = {2025},
  url       = {https://arxiv.org/abs/2504.12427},
}

@article{feifei2010crowdsourcing,
  title   = {Crowdsourcing, Benchmarking, and Other Cool Things},
  author  = {Fei-Fei, Li},
  journal = {CMU VASC Seminar Series},
  volume  = {16},
  pages   = {18--25},
  year    = {2010},
  url     = {https://www.image-net.org/static_files/papers/ImageNet_2010.pdf}
}

@misc{hhs_hipaa_privacy_rule,
  title        = {Health Information Privacy},
  author       = {{U.S. Department of Health and Human Services}},
  year         = {2025},
  institution  = {U.S. Department of Health and Human Services},
  url          = {https://www.hhs.gov/hipaa/for-professionals/privacy/index.html},
  note         = {HIPAA Privacy Rule guidance. Accessed 24 June 2026}
}

@misc{eu2016gdpr,
  title        = {Regulation (EU) 2016/679 of the European Parliament and of the Council of 27 April 2016 on the Protection of Natural Persons with Regard to the Processing of Personal Data and on the Free Movement of Such Data (General Data Protection Regulation)},
  author       = {{European Union}},
  year         = {2016},
  institution  = {European Parliament and Council of the European Union},
  url          = {https://eur-lex.europa.eu/eli/reg/2016/679/2016-05-04/eng},
  note         = {General Data Protection Regulation (GDPR). Accessed 24 June 2026}
}

@misc{oaic_health_privacy,
  title        = {Guide to Health Privacy},
  author       = {{Office of the Australian Information Commissioner}},
  year         = {2025},
  institution  = {Office of the Australian Information Commissioner},
  url          = {https://www.oaic.gov.au/privacy/privacy-guidance-for-organisations-and-government-agencies/health-service-providers/guide-to-health-privacy},
  note         = {Guidance for health service providers under the Privacy Act 1988 and Australian Privacy Principles. Accessed 24 June 2026}
}

@article{Kuo2026PrimeCVD,
  author    = {Kuo, Nicholas I-Hsien and Tania, Marzia Hoque and Gallego, Blanca and Jorm, Louisa R.},
  title     = {{PRIME-CVD}: Paired Synthetic Cohort and Structured {EMR}-Style Data Assets for Education in Cardiovascular Risk Modelling},
  journal   = {Scientific Data},
  year      = {2026},
  month     = {sep},
  doi       = {10.1038/s41597-026-08352-3},
  url       = {https://doi.org/10.1038/s41597-026-08352-3},
  issn      = {2052-4463},
  publisher = {Springer Nature}
}

@article{kuo2022health,
  title={The Health Gym: synthetic health-related datasets for the development of reinforcement learning algorithms},
  author={Kuo, Nicholas I-Hsien and Polizzotto, Mark N and Finfer, Simon and Garcia, Federico and S{\"o}nnerborg, Anders and Zazzi, Maurizio and B{\"o}hm, Michael and Kaiser, Rolf and Jorm, Louisa and Barbieri, Sebastiano},
  journal={Scientific data},
  volume={9},
  number={1},
  pages={693},
  year={2022},
  publisher={Nature Publishing Group UK London}
}

@article{nicholas2023generating,
  title={Generating synthetic clinical data that capture class imbalanced distributions with generative adversarial networks: Example using antiretroviral therapy for HIV},
  author={Kuo, Nicholas I-Hsien and Garcia, Federico and S{\"o}nnerborg, Anders and B{\"o}hm, Michael and Kaiser, Rolf and Zazzi, Maurizio and Polizzotto, Mark and Jorm, Louisa and Barbieri, Sebastiano and others},
  journal={Journal of Biomedical Informatics},
  volume={144},
  pages={104436},
  year={2023},
  publisher={Elsevier}
}

@inproceedings{nicholas2023synthetic,
  title={Synthetic Health-related Longitudinal Data with Mixed-type Variables Generated using Diffusion Models},
  author={Kuo, Nicholas I-Hsien and Garcia, Federico and Sonnerborg, Anders and Bohm, Michael and Kaiser, Rolf and Zazzi, Maurizio and Jorm, Louisa and Barbieri, Sebastiano},
  booktitle={NeurIPS 2023 Workshop on Synthetic Data Generation with Generative AI},
  year={2023},
}

@article{nicholas2025attention,
  title={Attention-based synthetic data generation for calibration-enhanced survival analysis: a case study for chronic kidney disease using electronic health records},
  author={Kuo, Nicholas I-Hsien and Gallego, Blanca and Jorm, Louisa},
  journal={Journal of Biomedical Informatics},
  pages={104928},
  year={2025},
  publisher={Elsevier}
}

@article{vallevik2024can,
  title={Can i trust my fake data--a comprehensive quality assessment framework for synthetic tabular data in healthcare},
  author={Vallevik, Vibeke Binz and Babic, Aleksandar and Marshall, Serena E and Elvatun, Severin and Br{\o}gger, Helga MB and Alagaratnam, Sharmini and Edwin, Bj{\o}rn and Veeraragavan, Narasimha R and Befring, Anne Kjersti and Nyg{\aa}rd, Jan F},
  journal={International Journal of Medical Informatics},
  volume={185},
  pages={105413},
  year={2024},
  publisher={Elsevier}
}

@article{kuo2026estimating,
  title={Estimating 5-year absolute risk of cardiovascular disease using routinely collected electronic medical records from Australian general practices},
  author={Kuo, Nicholas I-Hsien and Barbieri, Sebastiano and Arnott, Clare and Gallego, Blanca and Gandomkar, Ziba and Ferdousi, Shahana and Douglas, Kirsty and Woodward, Mark and Jorm, Louisa},
  journal={Heart},
  volume={112},
  number={12},
  pages={674--683},
  year={2026},
  publisher={BMJ Publishing Group Ltd and British Cardiovascular Society}
}

@article{pylypchuk2018cardiovascular,
  title={Cardiovascular disease risk prediction equations in 400 000 primary care patients in New Zealand: a derivation and validation study},
  author={Pylypchuk, Romana and Wells, Sue and Kerr, Andrew and Poppe, Katrina and Riddell, Tania and Harwood, Matire and Exeter, Dan and Mehta, Suneela and Grey, Corina and Wu, Billy P and others},
  journal={The Lancet},
  volume={391},
  number={10133},
  pages={1897--1907},
  year={2018},
  publisher={Elsevier}
}

@article{hippisley2017development,
  title={Development and validation of QRISK3 risk prediction algorithms to estimate future risk of cardiovascular disease: prospective cohort study},
  author={Hippisley-Cox, Julia and Coupland, Carol and Brindle, Peter},
  journal={bmj},
  volume={357},
  year={2017},
  publisher={British Medical Journal Publishing Group}
}

@article{khan2024development,
  title={Development and validation of the American Heart Association’s PREVENT equations},
  author={Khan, Sadiya S and Matsushita, Kunihiro and Sang, Yingying and Ballew, Shoshana H and Grams, Morgan E and Surapaneni, Aditya and Blaha, Michael J and Carson, April P and Chang, Alexander R and Ciemins, Elizabeth and others},
  journal={Circulation},
  volume={149},
  number={6},
  pages={430--449},
  year={2024},
  publisher={Lippincott Williams \& Wilkins Hagerstown, MD}
}

@article{cox1972regression,
  title={Regression models and life-tables},
  author={Cox, David R},
  journal={Journal of the royal statistical society: Series B (methodological)},
  volume={34},
  number={2},
  pages={187--202},
  year={1972},
  publisher={Wiley Online Library}
}

@misc{hinton2015distilling,
  title         = {Distilling the Knowledge in a Neural Network},
  author        = {Hinton, Geoffrey and Vinyals, Oriol and Dean, Jeff},
  year          = {2015},
  eprint        = {1503.02531},
  archivePrefix = {arXiv},
  primaryClass  = {stat.ML},
  url           = {https://arxiv.org/abs/1503.02531},
  note          = {Originally presented at the Deep Learning and Representation Learning Workshop, NIPS 2014}
}

@article{woo2025synthetic,
  title={Synthetic data distillation enables the extraction of clinical information at scale},
  author={Woo, Elizabeth Geena and Burkhart, Michael C and Alsentzer, Emily and Beaulieu-Jones, Brett K},
  journal={npj Digital Medicine},
  volume={8},
  number={1},
  pages={267},
  year={2025},
  publisher={Nature Publishing Group UK London}
}

@article{tran2024bioinstruct,
  title={BioInstruct: instruction tuning of large language models for biomedical natural language processing},
  author={Tran, Hieu and Yang, Zhichao and Yao, Zonghai and Yu, Hong},
  journal={Journal of the American Medical Informatics Association},
  volume={31},
  number={9},
  pages={1821--1832},
  year={2024},
  publisher={Oxford University Press}
}

@inproceedings{corbeil2025modular,
  title={A modular approach for clinical slms driven by synthetic data with pre-instruction tuning, model merging, and clinical-tasks alignment},
  author={Corbeil, Jean-Philippe and Dada, Amin and Attendu, Jean-Michel and Abacha, Asma Ben and Sordoni, Alessandro and Caccia, Lucas and Beaulieu, Fran{\c{c}}ois and Lin, Thomas and Kleesiek, Jens and Vozila, Paul},
  booktitle={Proceedings of the 63rd Annual Meeting of the Association for Computational Linguistics (Volume 1: Long Papers)},
  pages={19352--19374},
  year={2025}
}

@inproceedings{yu2025finemedlm,
  title     = {FineMedLM-o1: Enhancing Medical Knowledge Reasoning Ability of LLM from Supervised Fine-Tuning to Test-Time Training},
  author    = {Yu, Hongzhou and Cheng, Tianhao and Wang, Yingwen and He, Wen and Wang, Qing and Cheng, Ying and Zhang, Yuejie and Feng, Rui and Zhang, Xiaobo},
  booktitle = {Proceedings of the Second Conference on Language Modeling (COLM)},
  year      = {2025},
  url       = {https://arxiv.org/abs/2501.09213},
  note      = {Also available as arXiv:2501.09213}
}

@inproceedings{kumichev2024medsyn,
  title={Medsyn: Llm-based synthetic medical text generation framework},
  author={Kumichev, Gleb and Blinov, Pavel and Kuzkina, Yulia and Goncharov, Vasily and Zubkova, Galina and Zenovkin, Nikolai and Goncharov, Aleksei and Savchenko, Andrey},
  booktitle={Joint European Conference on Machine Learning and Knowledge Discovery in Databases},
  pages={215--230},
  year={2024},
  organization={Springer}
}

@inproceedings{brodersen2010balanced,
  title={The balanced accuracy and its posterior distribution},
  author={Brodersen, Kay Henning and Ong, Cheng Soon and Stephan, Klaas Enno and Buhmann, Joachim M},
  booktitle={2010 20th international conference on pattern recognition},
  pages={3121--3124},
  year={2010},
  organization={IEEE}
}

@inproceedings{lin2004rouge,
  title     = {ROUGE: A Package for Automatic Evaluation of Summaries},
  author    = {Lin, Chin-Yew},
  booktitle = {Text Summarization Branches Out: Proceedings of the ACL-04 Workshop},
  pages      = {74--81},
  year       = {2004},
  address    = {Barcelona, Spain},
  publisher  = {Association for Computational Linguistics},
  url        = {https://aclanthology.org/W04-1013/}
}

@inproceedings{zhang2020bertscore,
  title     = {BERTScore: Evaluating Text Generation with BERT},
  author    = {Zhang, Tianyi and Kishore, Varsha and Wu, Felix and Weinberger, Kilian Q. and Artzi, Yoav},
  booktitle = {Proceedings of the International Conference on Learning Representations (ICLR)},
  year      = {2020},
  url       = {https://openreview.net/forum?id=SkeHuCVFDr},
  note      = {Originally released as arXiv:1904.09675}
}

@inproceedings{sellam2020bleurt,
  title={BLEURT: Learning robust metrics for text generation},
  author={Sellam, Thibault and Das, Dipanjan and Parikh, Ankur},
  booktitle={Proceedings of the 58th annual meeting of the association for computational linguistics},
  pages={7881--7892},
  year={2020}
}

@article{zheng2023judging,
  title={Judging llm-as-a-judge with mt-bench and chatbot arena},
  author={Zheng, Lianmin and Chiang, Wei-Lin and Sheng, Ying and Zhuang, Siyuan and Wu, Zhanghao and Zhuang, Yonghao and Lin, Zi and Li, Zhuohan and Li, Dacheng and Xing, Eric and others},
  journal={Advances in neural information processing systems},
  volume={36},
  pages={46595--46623},
  year={2023}
}

@article{bordes2013translating,
  title={Translating embeddings for modeling multi-relational data},
  author={Bordes, Antoine and Usunier, Nicolas and Garcia-Duran, Alberto and Weston, Jason and Yakhnenko, Oksana},
  journal={Advances in neural information processing systems},
  volume={26},
  year={2013}
}

@article{hui2024qwen2,
  title={Qwen2. 5-coder technical report},
  author={Hui, Binyuan and Yang, Jian and Cui, Zeyu and Yang, Jiaxi and Liu, Dayiheng and Zhang, Lei and Liu, Tianyu and Zhang, Jiajun and Yu, Bowen and Lu, Keming and others},
  journal={arXiv preprint arXiv:2409.12186},
  year={2024}
}

@article{yang2025qwen3,
  title={Qwen3 technical report},
  author={Yang, An and Li, Anfeng and Yang, Baosong and Zhang, Beichen and Hui, Binyuan and Zheng, Bo and Yu, Bowen and Gao, Chang and Huang, Chengen and Lv, Chenxu and others},
  journal={arXiv preprint arXiv:2505.09388},
  year={2025}
}

@misc{qwen25_15b_instruct,
  author       = {{Qwen Team}},
  title        = {{Qwen2.5-1.5B-Instruct}},
  year         = {2024},
  howpublished = {\url{https://huggingface.co/Qwen/Qwen2.5-1.5B-Instruct}},
  note         = {Hugging Face model repository. Accessed: 2026-07-06}
}

@misc{qwen25_7b_instruct,
  author       = {{Qwen Team}},
  title        = {{Qwen2.5-7B-Instruct}},
  year         = {2024},
  howpublished = {\url{https://huggingface.co/Qwen/Qwen2.5-7B-Instruct}},
  note         = {Hugging Face model repository. Accessed: 2026-07-06}
}

@misc{qwen25_32b_instruct,
  author       = {{Qwen Team}},
  title        = {{Qwen2.5-32B-Instruct}},
  year         = {2024},
  howpublished = {\url{https://huggingface.co/Qwen/Qwen2.5-32B-Instruct}},
  note         = {Hugging Face model repository. Accessed: 2026-07-06}
}

@misc{qwen25_coder_32b_instruct,
  author       = {{Qwen Team}},
  title        = {{Qwen2.5-Coder-32B-Instruct}},
  year         = {2024},
  howpublished = {\url{https://huggingface.co/Qwen/Qwen2.5-Coder-32B-Instruct}},
  note         = {Hugging Face model repository. Accessed: 2026-07-06}
}

@misc{qwen25_72b_instruct,
  author       = {{Qwen Team}},
  title        = {{Qwen2.5-72B-Instruct}},
  year         = {2024},
  howpublished = {\url{https://huggingface.co/Qwen/Qwen2.5-72B-Instruct}},
  note         = {Hugging Face model repository. Accessed: 2026-07-06}
}

@misc{qwen3_32b,
  author       = {{Qwen Team}},
  title        = {{Qwen3-32B}},
  year         = {2025},
  howpublished = {\url{https://huggingface.co/Qwen/Qwen3-32B}},
  note         = {Hugging Face model repository. Accessed: 2026-07-06}
}

@article{guo2025deepseek,
  title={DeepSeek-R1 incentivizes reasoning in LLMs through reinforcement learning},
  author={Guo, Daya and Yang, Dejian and Zhang, Haowei and Song, Junxiao and Wang, Peiyi and Zhu, Qihao and Xu, Runxin and Zhang, Ruoyu and Ma, Shirong and Bi, Xiao and others},
  journal={Nature},
  volume={645},
  number={8081},
  pages={633--638},
  year={2025},
  publisher={Nature Publishing Group UK London}
}

@misc{deepseek_r1_distill_qwen_15b,
  author       = {{DeepSeek AI}},
  title        = {{DeepSeek-R1-Distill-Qwen-1.5B}},
  year         = {2025},
  howpublished = {\url{https://huggingface.co/deepseek-ai/DeepSeek-R1-Distill-Qwen-1.5B}},
  note         = {Hugging Face model repository. Accessed: 2026-07-06}
}

@misc{deepseek_r1_distill_qwen_7b,
  author       = {{DeepSeek AI}},
  title        = {{DeepSeek-R1-Distill-Qwen-7B}},
  year         = {2025},
  howpublished = {\url{https://huggingface.co/deepseek-ai/DeepSeek-R1-Distill-Qwen-7B}},
  note         = {Hugging Face model repository. Accessed: 2026-07-06}
}

@misc{deepseek_r1_distill_qwen_32b,
  author       = {{DeepSeek AI}},
  title        = {{DeepSeek-R1-Distill-Qwen-32B}},
  year         = {2025},
  howpublished = {\url{https://huggingface.co/deepseek-ai/DeepSeek-R1-Distill-Qwen-32B}},
  note         = {Hugging Face model repository. Accessed: 2026-07-06}
}

@misc{deepseek_r1_distill_llama_8b,
  author       = {{DeepSeek AI}},
  title        = {{DeepSeek-R1-Distill-Llama-8B}},
  year         = {2025},
  howpublished = {\url{https://huggingface.co/deepseek-ai/DeepSeek-R1-Distill-Llama-8B}},
  note         = {Hugging Face model repository. Accessed: 2026-07-06}
}

@misc{deepseek_r1_distill_llama_70b,
  author       = {{DeepSeek AI}},
  title        = {{DeepSeek-R1-Distill-Llama-70B}},
  year         = {2025},
  howpublished = {\url{https://huggingface.co/deepseek-ai/DeepSeek-R1-Distill-Llama-70B}},
  note         = {Hugging Face model repository. Accessed: 2026-07-06}
}

@inproceedings{grattafiori2024llama,
  author       = {Grattafiori, Aaron and Dubey, Abhimanyu and Jauhri, Abhinav and Pandey, Abhinav and Kadian, Abhishek and Al-Dahle, Ahmad and Letman, Aiesha and Mathur, Akhil and Schelten, Alan and Vaughan, Alex and others},
  title        = {The {Llama} 3 Herd of Models},
  booktitle    = {Advances in Neural Information Processing Systems (NeurIPS 2024)},
  year         = {2024},
  publisher    = {Curran Associates, Inc.},
  eprint       = {2407.21783},
  archivePrefix = {arXiv},
  primaryClass = {cs.CL},
  url          = {https://arxiv.org/abs/2407.21783}
}

@misc{meta2024llama33_modelcard,
  author       = {{Meta}},
  title        = {{Llama 3.3 Model Card and Prompt Format}},
  year         = {2024},
  howpublished = {\url{https://developer.meta.com/ai/docs/model-cards-and-prompt-formats/llama3_3/}},
  note         = {Meta AI documentation. Accessed: 2026-07-06}
}

@misc{llama31_8b_instruct,
  author       = {{Meta AI}},
  title        = {{Llama-3.1-8B-Instruct}},
  year         = {2024},
  howpublished = {\url{https://huggingface.co/meta-llama/Llama-3.1-8B-Instruct}},
  note         = {Hugging Face model repository. Accessed: 2026-07-06}
}

@misc{llama33_70b_instruct,
  author       = {{Meta AI}},
  title        = {{Llama-3.3-70B-Instruct}},
  year         = {2024},
  howpublished = {\url{https://huggingface.co/meta-llama/Llama-3.3-70B-Instruct}},
  note         = {Hugging Face model repository. Accessed: 2026-07-06}
}

@misc{jiang2023mistral7b,
  author        = {Jiang, Albert Q. and Sablayrolles, Alexandre and Mensch, Arthur and Bamford, Chris and Chaplot, Devendra Singh and de las Casas, Diego and Bressand, Florian and Lengyel, Gianna and Lample, Guillaume and Saulnier, Lucile and Lavaud, L{\'e}lio Renard and Lachaux, Marie-Anne and Stock, Pierre and Le Scao, Teven and Lavril, Thibaut and Wang, Thomas and Lacroix, Timoth{\'e}e and El Sayed, William},
  title         = {Mistral 7B},
  year          = {2023},
  eprint        = {2310.06825},
  archivePrefix = {arXiv},
  primaryClass  = {cs.CL},
  url           = {https://arxiv.org/abs/2310.06825},
  note          = {arXiv preprint}
}

@misc{mistralai2024mistralnemo,
  author       = {{Mistral AI}},
  title        = {{Introducing Mistral NeMo}},
  year         = {2024},
  howpublished = {\url{https://mistral.ai/news/mistral-nemo/}},
  note         = {Mistral AI blog. Accessed: 2026-07-06}
}

@misc{mistralai2025mistralsmall3,
  author       = {{Mistral AI}},
  title        = {{Introducing Mistral Small 3}},
  year         = {2025},
  howpublished = {\url{https://mistral.ai/news/mistral-small-3/}},
  note         = {Mistral AI blog. Accessed: 2026-07-06}
}

@misc{mistralai2025mistralsmall31,
  author       = {{Mistral AI}},
  title        = {{Introducing Mistral Small 3.1}},
  year         = {2025},
  howpublished = {\url{https://mistral.ai/news/mistral-small-3-1/}},
  note         = {Mistral AI blog. Accessed: 2026-07-06}
}

@misc{mistral7b_instruct_v03,
  author       = {{Mistral AI}},
  title        = {{Mistral-7B-Instruct-v0.3}},
  year         = {2024},
  howpublished = {\url{https://huggingface.co/mistralai/Mistral-7B-Instruct-v0.3}},
  note         = {Hugging Face model repository. Accessed: 2026-07-06}
}

@misc{mistral_nemo_instruct_2407,
  author       = {{Mistral AI}},
  title        = {{Mistral-Nemo-Instruct-2407}},
  year         = {2024},
  howpublished = {\url{https://huggingface.co/mistralai/Mistral-Nemo-Instruct-2407}},
  note         = {Hugging Face model repository. Accessed: 2026-07-06}
}

@misc{mistral_small_24b_instruct_2501,
  author       = {{Mistral AI}},
  title        = {{Mistral-Small-24B-Instruct-2501}},
  year         = {2025},
  howpublished = {\url{https://huggingface.co/mistralai/Mistral-Small-24B-Instruct-2501}},
  note         = {Hugging Face model repository. Accessed: 2026-07-06}
}

@misc{mistral_small31_24b_instruct_2503,
  author       = {{Mistral AI}},
  title        = {{Mistral-Small-3.1-24B-Instruct-2503}},
  year         = {2025},
  howpublished = {\url{https://huggingface.co/mistralai/Mistral-Small-3.1-24B-Instruct-2503}},
  note         = {Hugging Face model repository. Accessed: 2026-07-06}
}

@misc{ibm2024docling_rag_granite31,
  author       = {{IBM}},
  title        = {{RAG with Docling and Granite 3.1}},
  year         = {2024},
  howpublished = {\url{https://www.ibm.com/granite/docs/use-cases/docling-rag/}},
  note         = {IBM Granite documentation. Accessed: 2026-07-06}
}

@misc{granite31_2b_instruct,
  author       = {{IBM}},
  title        = {{Granite-3.1-2B-Instruct}},
  year         = {2024},
  howpublished = {\url{https://huggingface.co/ibm-granite/granite-3.1-2b-instruct}},
  note         = {Hugging Face model repository. Accessed: 2026-07-06}
}

@misc{abdin2024phi3,
  author        = {Abdin, Marah and Aneja, Jyoti and Awadalla, Hany and Awadallah, Ahmed and Awan, Ammar Ahmad and Bach, Nguyen and Bahree, Amit and Bakhtiari, Arash and Bao, Jianmin and Behl, Harkirat and Benhaim, Alon and Bilenko, Misha and Bjorck, Johan and Bubeck, S{\'e}bastien and Cai, Martin and Cai, Qin and Chaudhary, Vishrav and Chen, Dong and Chen, Dongdong and Chen, Weizhu and Chen, Yen-Chun and Chen, Yi-Ling and Cheng, Hao and Chopra, Parul and Dai, Xiyang and Dixon, Matthew and Eldan, Ronen and Fragoso, Victor and Gao, Jianfeng and others},
  title         = {Phi-3 Technical Report: A Highly Capable Language Model Locally on Your Phone},
  year          = {2024},
  eprint        = {2404.14219},
  archivePrefix = {arXiv},
  primaryClass  = {cs.CL},
  url           = {https://arxiv.org/abs/2404.14219},
  note          = {arXiv preprint}
}

@misc{phi35_mini_instruct,
  author       = {{Microsoft}},
  title        = {{Phi-3.5-mini-instruct}},
  year         = {2024},
  howpublished = {\url{https://huggingface.co/microsoft/Phi-3.5-mini-instruct}},
  note         = {Hugging Face model repository. Accessed: 2026-07-06}
}

@article{allal2025smollm2,
  title={SmolLM2: When Smol Goes Big--Data-Centric Training of a Small Language Model},
  author={Allal, Loubna Ben and Lozhkov, Anton and Bakouch, Elie and Bl{\'a}zquez, Gabriel Mart{\'\i}n and Penedo, Guilherme and Tunstall, Lewis and Marafioti, Andr{\'e}s and Kydl{\'\i}{\v{c}}ek, Hynek and Lajar{\'\i}n, Agust{\'\i}n Piqueres and Srivastav, Vaibhav and others},
  journal={arXiv preprint arXiv:2502.02737},
  year={2025}
}

@misc{smollm2_17b_instruct,
  author       = {{Hugging Face}},
  title        = {{SmolLM2-1.7B-Instruct}},
  year         = {2024},
  howpublished = {\url{https://huggingface.co/HuggingFaceTB/SmolLM2-1.7B-Instruct}},
  note         = {Hugging Face model repository. Accessed: 2026-07-06}
}

@misc{google2025gemini35flash,
  author       = {{Google}},
  title        = {{Gemini 3.5: Gemini 3.5 Flash}},
  year         = {2025},
  howpublished = {\url{https://blog.google/innovation-and-ai/models-and-research/gemini-models/gemini-3-5/\#gemini-3-5-flash}},
  note         = {Google AI Blog. Accessed: 2026-07-06}
}

@misc{openai2026gpt55instant,
  author       = {{OpenAI}},
  title        = {{GPT-5.5 Instant}},
  year         = {2026},
  howpublished = {\url{https://openai.com/index/gpt-5-5-instant/}},
  note         = {OpenAI product page. Accessed: 2026-07-06}
}

@misc{microsoft2025copilot_thinkdeeper,
  author       = {{Microsoft}},
  title        = {{Announcing Free Unlimited Access to Think Deeper and Voice}},
  year         = {2025},
  howpublished = {\url{https://www.microsoft.com/en-us/microsoft-copilot/blog/2025/02/25/announcing-free-unlimited-access-to-think-deeper-and-voice/}},
  note         = {Microsoft Copilot Blog. Accessed: 2026-07-06}
}

@article{kojima2022large,
  title={Large language models are zero-shot reasoners},
  author={Kojima, Takeshi and Gu, Shixiang Shane and Reid, Machel and Matsuo, Yutaka and Iwasawa, Yusuke},
  journal={Advances in neural information processing systems},
  volume={35},
  pages={22199--22213},
  year={2022}
}

@article{van2008visualizing,
  title={Visualizing data using t-SNE.},
  author={Van der Maaten, Laurens and Hinton, Geoffrey},
  journal={Journal of machine learning research},
  volume={9},
  number={11},
  year={2008}
}

@misc{llama3_med42_8b,
  author       = {{M42 Health}},
  title        = {{Llama3-Med42-8B}},
  year         = {2024},
  howpublished = {\url{https://huggingface.co/m42-health/Llama3-Med42-8B}},
  note         = {Hugging Face model repository},
}

@misc{med42v2,
Author = {Cl{\'e}ment Christophe and Praveen K Kanithi and Tathagata Raha and Shadab Khan and Marco AF Pimentel},
Title = {Med42-v2: A Suite of Clinical LLMs},
Year = {2024},
Eprint = {arXiv:2408.06142},
url={https://arxiv.org/abs/2408.06142}, 
}

@article{cong2022data,
  title={Data pricing in machine learning pipelines: Z. Cong et al.},
  author={Cong, Zicun and Luo, Xuan and Pei, Jian and Zhu, Feida and Zhang, Yong},
  journal={Knowledge and Information Systems},
  volume={64},
  number={6},
  pages={1417--1455},
  year={2022},
  publisher={Springer}
}

@article{malin2026privacy,
  title={Privacy and Security Throughout the Health Data Life Cycle: From Primary Care to Research Networks},
  author={Malin, Bradley A and Yan, Chao and Bonomi, Luca},
  journal={Annual Review of Biomedical Data Science},
  volume={9},
  year={2026},
  publisher={Annual Reviews}
}

@article{kuo2026synthetic,
  title={Synthetic but Not Realistic: The Evaluation Challenge in Generative Modelling for Structured Electronic Medical Records},
  author={Kuo, Nicholas I-Hsien and Gallego, Blanca and Jorm, Louisa and others},
  journal={arXiv preprint arXiv:2606.08903},
  year={2026}
}

@article{kuo2024ck4gen,
  title={Ck4gen: A knowledge distillation framework for generating high-utility synthetic survival datasets in healthcare},
  author={Kuo, Nicholas I-Hsien and Gallego, Blanca and Jorm, Louisa and others},
  journal={arXiv preprint arXiv:2410.16872},
  year={2024}
}

@article{collins2015transparent,
  title={Transparent reporting of a multivariable prediction model for individual prognosis or diagnosis (TRIPOD): the TRIPOD statement},
  author={Collins, Gary S and Reitsma, Johannes B and Altman, Douglas G and Moons, Karel GM},
  journal={Journal of British Surgery},
  volume={102},
  number={3},
  pages={148--158},
  year={2015},
  publisher={Oxford University Press}
}

@article{von2007strengthening,
  title={The Strengthening the Reporting of Observational Studies in Epidemiology (STROBE) statement: guidelines for reporting observational studies},
  author={Von Elm, Erik and Altman, Douglas G and Egger, Matthias and Pocock, Stuart J and G{\o}tzsche, Peter C and Vandenbroucke, Jan P},
  journal={The lancet},
  volume={370},
  number={9596},
  pages={1453--1457},
  year={2007},
  publisher={Elsevier}
}

@article{goodfellow2014generative,
  title={Generative adversarial nets},
  author={Goodfellow, Ian J and Pouget-Abadie, Jean and Mirza, Mehdi and Xu, Bing and Warde-Farley, David and Ozair, Sherjil and Courville, Aaron and Bengio, Yoshua},
  journal={Advances in neural information processing systems},
  volume={27},
  year={2014}
}

@article{kingma2013auto,
  title={Auto-encoding variational bayes},
  author={Kingma, Diederik P and Welling, Max},
  journal={arXiv preprint arXiv:1312.6114},
  year={2013}
}

@article{ho2020denoising,
  title={Denoising diffusion probabilistic models},
  author={Ho, Jonathan and Jain, Ajay and Abbeel, Pieter},
  journal={Advances in neural information processing systems},
  volume={33},
  pages={6840--6851},
  year={2020}
}

@article{el2011systematic,
  title={A systematic review of re-identification attacks on health data},
  author={El Emam, Khaled and Jonker, Elizabeth and Arbuckle, Luk and Malin, Bradley},
  journal={PloS one},
  volume={6},
  number={12},
  pages={e28071},
  year={2011},
  publisher={Public Library of Science, San Francisco, USA}
}

@article{figueira2022survey,
  title={Survey on synthetic data generation, evaluation methods and GANs},
  author={Figueira, Alvaro and Vaz, Bruno},
  journal={Mathematics},
  volume={10},
  number={15},
  pages={2733},
  year={2022},
  publisher={MDPI}
}

@article{brown2020language,
  title={Language models are few-shot learners},
  author={Brown, Tom and Mann, Benjamin and Ryder, Nick and Subbiah, Melanie and Kaplan, Jared D and Dhariwal, Prafulla and Neelakantan, Arvind and Shyam, Pranav and Sastry, Girish and Askell, Amanda and others},
  journal={Advances in neural information processing systems},
  volume={33},
  pages={1877--1901},
  year={2020}
}

@article{goodfellow2016nips,
  title={NIPS 2016 Tutorial: Generative Adversarial Networks},
  author={Goodfellow, Ian},
  journal={arXiv preprint arXiv:1701.00160},
  year={2016}
}

@inproceedings{du2026escaping,
  title={Escaping Mode Collapse in LLM Generation via Geometric Regulation},
  author={Du, Xin and Tanaka-Ishii, Kumiko},
  booktitle={International Conference on Machine Learning (ICML)},
  year={2026},
  url={https://openreview.net/forum?id=CklwnmcPYx}
}

@misc{neurips2026paperchecklist,
  author       = {{Neural Information Processing Systems}},
  title        = {NeurIPS Paper Checklist Guidelines},
  howpublished = {\url{https://neurips.cc/public/guides/PaperChecklist}},
  year         = {2026},
  note         = {Accessed: 2026-11-04}
}

@inproceedings{hao2025llmsyn,
  title={Llmsyn: Generating synthetic electronic health records without patient-level data},
  author={Hao, Yijie and He, Huan and Ho, Joyce C},
  year={2025},
  organization={Proceedings of the 9th Machine Learning for Healthcare Conference}
}

@article{marchesi2025generative,
  title={Generative AI mitigates representation bias and improves model fairness through synthetic health data},
  author={Marchesi, Raffaele and Micheletti, Nicolo and Kuo, Nicholas I-Hsien and Barbieri, Sebastiano and Jurman, Giuseppe and Osmani, Venet},
  journal={PLOS Computational Biology},
  volume={21},
  number={5},
  pages={e1013080},
  year={2025},
  publisher={Public Library of Science, San Francisco, CA USA}
}

@article{akagi2026high,
  title={High-Fidelity Longitudinal Patient Simulation Using Real-World Data},
  author={Akagi, Yu and Seki, Tomohisa and Ito, Hiromasa and Takiguchi, Toru and Ohe, Kazuhiko and Kawazoe, Yoshimasa},
  journal={arXiv preprint arXiv:2601.17310},
  year={2026}
}

\newpage
\includepdf[pages=-]{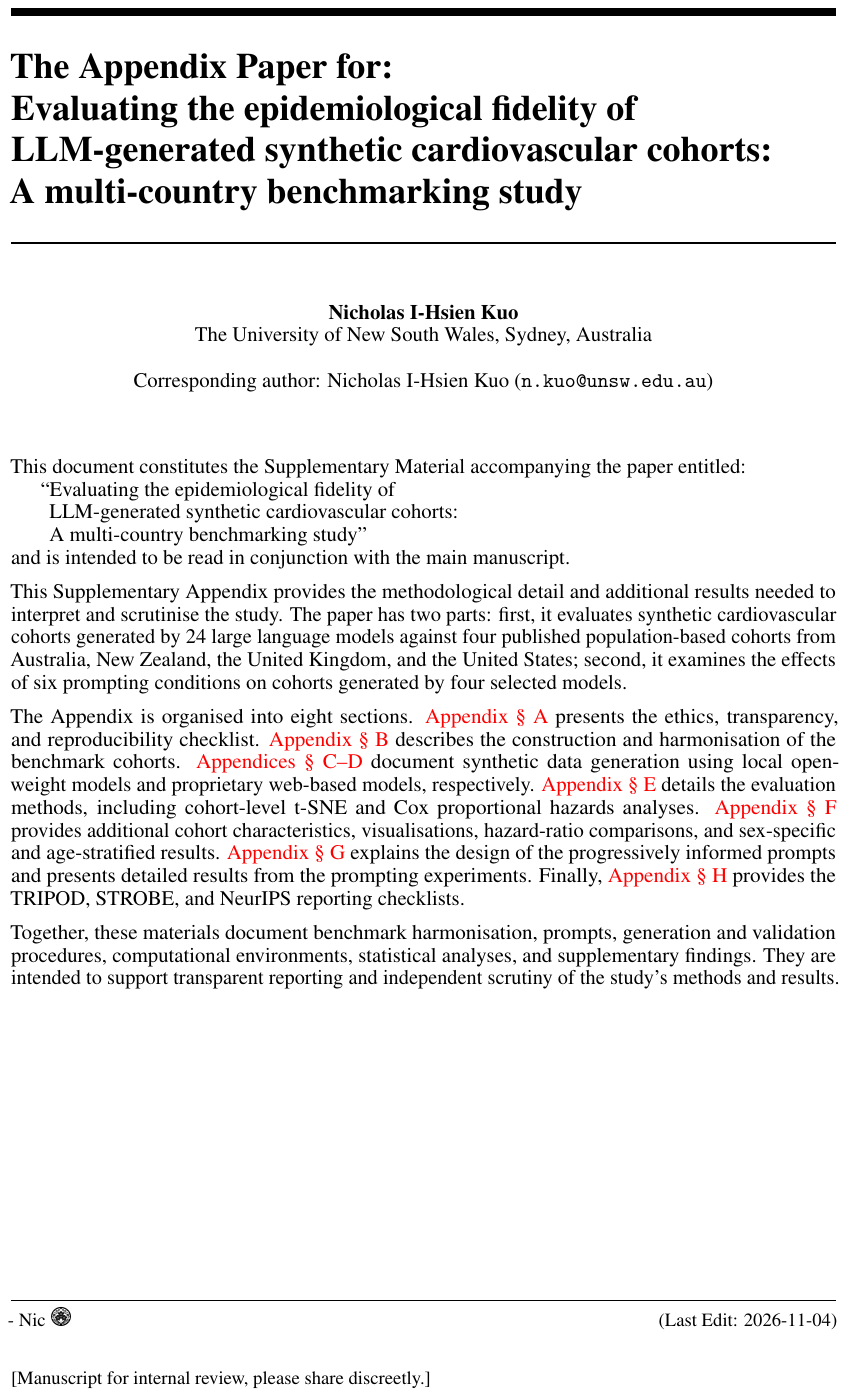}

\end{document}